\documentclass[11pt,a4paper]{article}

\usepackage[preprint]{acl}
\usepackage{times}
\usepackage{latexsym}
\usepackage[T1]{fontenc}
\usepackage[utf8]{inputenc}
\usepackage{microtype}
\usepackage{inconsolata}
\usepackage{graphicx}
\usepackage{amsmath,amssymb}
\usepackage{booktabs}
\usepackage{placeins}
\usepackage[shortlabels]{enumitem}
\usepackage[table]{xcolor}

\newcommand{\paperValue}[2]{#2}

\title{RadCoG: Diagnosing Chest X-Ray Report Generators with a Finding Co-Occurrence~Graph}

\author{Junhyeok Lee$^{1,2}$, Han Jang$^{1,2}$, Songsoo Kim$^{2}$, Minseo Choi$^{2}$, Kyu Sung Choi$^{1,2}$ \\
  $^{1}$Seoul National University \quad $^{2}$Seoul National University Hospital}

\begin{document}
\maketitle

\begin{abstract}
Automatic metrics for chest X-ray report generation return one overall score, hiding whether a generator misses co-occurring findings or adds rare findings by association.
We introduce RadCoG, a corpus-level diagnostic metric that maps reports onto a training-label co-occurrence graph with a deterministic attribute-aware extractor.
It returns RadCoG-Rec for attribute-aware recovery of linked pairs and RadCoG-Assoc for avoidance of false rare findings beside common companions.
Rare-finding deletion lowers RadCoG-Rec to \paperValue{
}{0.333}, companion rare additions lower RadCoG-Assoc to \paperValue{
}{0.069} versus \paperValue{
}{1.000} under random additions, and swapping errors across studies at fixed label counts shifts the two scores from 0.462 to 0.734 and from 0.064 to 1.000 at identical Macro-F1.
Across six vision-language models on two cohorts, every model misses rare pairs more often than common pairs across threshold settings, and five per cohort add rare findings more often beside companions, scoring down to 0.534 on MIMIC-CXR and 0.327 on ReXGradient.
Flagged reports carry \paperValue{
}{1.4} and \paperValue{
}{2.3} times as many radiologist-counted missed and false findings.
On single reports, extractor error counts lead on error-count sets with no further error reduction from per-report graph scores while 26-label F1 leads on preferences, establishing RadCoG as a corpus-level diagnostic decomposition alongside per-report error counts.
\end{abstract}

\section{Introduction}
\label{sec:intro}

\begin{figure*}[t]
\centering
\includegraphics[width=\textwidth]{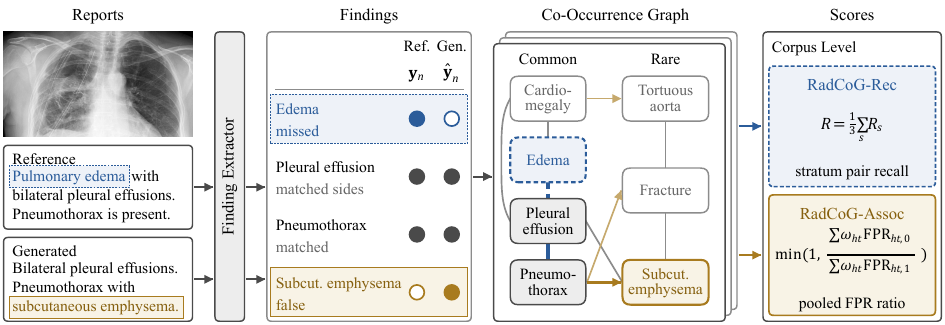}
\caption{RadCoG on one study with constructed reports and part of the graph. Blue lines are reference pairs, dashed when missed. The thick gold arrow leads from the linked common finding (companion) to the false rare finding, and FPR is the false-positive rate of the rare finding.}
\label{fig:overview}
\end{figure*}

Off-the-shelf chest X-ray and general medical vision-language models now draft the Findings section of a chest X-ray report from the image \citep{chen2024chexagent,bannur2024maira2,xu2025lingshu,sellergren2026medgemma15,liu2026unirg,zhang2026chexone}.
Model selection therefore rests on automatic evaluation metrics because radiologists cannot read every generated output.
Word-overlap metrics compare phrasing \citep{papineni2002bleu,lin2004rouge,vedantam2015cider}, BERTScore compares token embeddings \citep{zhang2020bertscore}, and BLEU and Consensus-based Image Description Evaluation (CIDEr) have scored random clinical sentences above clinically accurate drafts \citep{boag2020baselines}.
Radiology metrics compare observation labels \citep{smit2020combining}, entity-relation graphs \citep{jain2021radgraph}, entity embeddings \citep{zhao2024ratescore}, learned metric regressions \citep{yu2023evaluating}, and large language model judges \citep{ostmeier2024green,huang2024fineradscore,baharoon2026crimson,corbiere2026radmatch}.
Even judges that list individual errors inspect one report at a time, and benchmarks still rank each generator by one average.\looseness=-1

One value per model hides how a generator fails.
Chest X-ray findings arrive in clinical groups such as cardiomegaly, edema, and pleural effusion in heart failure.
A first failure is the \emph{missed pair}, where a report omits one of two co-occurring findings or misstates its location or severity, most often on rare findings \citep{holste2024towards,lin2025cxr}.
An average over words or findings scores each member alone and dilutes omissions among frequent normal statements.
A second failure is the \emph{false finding by association}, a rare finding added because its usual companion is present.
Classifiers rely on device or acquisition shortcuts \citep{oakdenrayner2020hidden,degrave2021ai}, and report decoders trained on clinical text likewise absorb finding co-occurrence priors.
An overall false-positive rate hides the jump inside studies containing the companion.

The two failures pull in opposite directions.
A generator that writes fewer findings adds less by association but misses more pairs, so one combined average over both hides which error occurs.

We introduce RadCoG, a corpus-level diagnostic metric for chest X-ray reports that gives each failure its own score (Figure~\ref{fig:overview}).
RadCoG reads a report as a set of linked findings rather than as independent labels.
A graph estimated once from training labels records which findings co-occur above chance.
RadCoG-Rec averages pair recovery across common--common, common--rare, and rare--rare positive edges so frequent findings cannot dilute missed rare pairs.
Along directed common-to-rare edges, RadCoG-Assoc compares rare-finding false-positive rates with and without the companion so companion-free studies cannot mask associative additions.
A deterministic extractor maps reference and generated reports with location and severity onto the graph without a learned judge, so wrong-side findings do not count as recovered.\looseness=-1

Our contributions are threefold:
\begin{itemize}[noitemsep,topsep=2pt,leftmargin=*]
\item We introduce RadCoG, a deterministic graph framework that decomposes corpus-level co-occurrence errors into attribute-aware pair recovery (RadCoG-Rec) and avoidance of companion-triggered false rare findings (RadCoG-Assoc).\looseness=-1
\item Controlled label and text perturbations, error swaps at fixed label counts, and sensitivity checks across all eight graph thresholds verify that each score isolates its target failure mode where corpus co-occurrence similarity and 26-label Macro-F1 cannot.\looseness=-1
\item Across six public vision-language models on two cohorts, every model misses most rare-finding pairs and most add rare findings beside companions. RadCoG's flags match radiologists' missed and false counts, while extractor error counts capture single-report error totals without further gain from per-report graph scores.\looseness=-1
\end{itemize}

\section{Related Work}
\label{sec:related}

\paragraph{Report-level metrics.}
BLEU \citep{papineni2002bleu}, ROUGE \citep{lin2004rouge}, CIDEr \citep{vedantam2015cider}, and BERTScore \citep{zhang2020bertscore} entered radiology from translation, summarization, and captioning.
Clinical metrics compare 14-observation CheXpert or CheXbert labels \citep{irvin2019chexpert,smit2020combining} and CheXbert vector similarity \citep{endo2021retrieval}.
Other metrics score within-report entity and relation graphs in RadGraph \citep{jain2021radgraph,delbrouck2024radgraphxl}, entity embeddings in RaTEScore \citep{zhao2024ratescore}, or a regression fitted to radiologist error counts in RadCliQ \citep{yu2023evaluating}, all benchmarked on single reports \citep{calamida2024radevalx,xu2025radeval}.
Unlike RadGraph's within-report mention graphs, RadCoG maps reports onto a corpus-level disease co-occurrence graph to separate missed pairs from associative additions.\looseness=-1

\paragraph{Metrics that name errors.}
Large language model judges categorize errors within a single report.
GREEN counts clinically significant errors with explanations \citep{ostmeier2024green}, and FineRadScore edits reports line by line with severity grades \citep{huang2024fineradscore}.
CRIMSON weights false findings, omissions, and attribute errors by clinical significance \citep{baharoon2026crimson}, and RadMatch aligns findings one by one to grade each aligned pair's attributes \citep{corbiere2026radmatch}.
These judges need a neural evaluator and grade findings independently within one report, whereas RadCoG deterministically pools conditional rates across a corpus to detect associative additions.

\paragraph{Co-occurrence in chest radiographs.}
Chest X-ray findings follow a long-tailed distribution \citep{wang2017chestxray8,holste2022long,holste2024towards,lin2025cxr}.
Recognition models often encode disease relations and label co-occurrence as an inductive bias \citep{lian2021structure,shao2026trcgl}.
Co-occurrence can also act as a shortcut, as classifiers rely on chest drains to detect pneumothorax \citep{oakdenrayner2020hidden} or hospital cues to detect COVID-19 \citep{degrave2021ai}.
RadCoG turns finding co-occurrence into an external diagnostic benchmark for text generators, testing whether drafts preserve true pairs without hallucinating rare companions.\looseness=-1

\section{Method}
\label{sec:method}

RadCoG maps each report onto a training-label co-occurrence graph and compares generated with reference reports through two corpus scores (Figure~\ref{fig:overview}).

\subsection{Finding Co-Occurrence Graph}
\label{sec:graph}

\begin{figure}[t]
\centering
\includegraphics[width=\columnwidth]{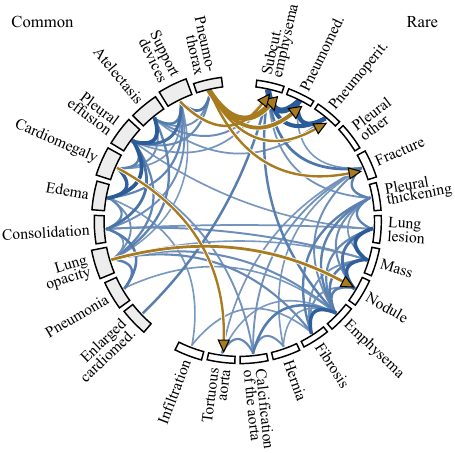}
\caption{Finding co-occurrence graph on MIMIC-CXR (common in gray, rare in white). Blue lines are positive edges, gold arrows are directed common--rare edges, and thickness marks weight and prevalence. Cardiomed.\ is cardiomediastinum, pneumomed.\ is pneumomediastinum, pneumoperit.\ is pneumoperitoneum, and subcut.\ is~\mbox{subcutaneous}.}
\label{fig:graph}
\end{figure}

A metric that scores findings one by one has no notion of a pair.
We define a graph over the $K=26$ Chest X-Ray Long-Tail (CXR-LT) labels \citep{holste2024towards,lin2025cxr}.
They comprise 24 thoracic findings, Support Devices, and an isolated Normal node (index $\nu$).
From $Y^{\mathrm{tr}} \in \{0,1\}^{M\times K}$ over $M$ training studies (radiographic examinations), we compute label prevalences $p_i$ and pair prevalences $p_{ij}$.

Raw co-occurrence counts mostly reflect how frequent each label is.
We weight a pair by its smoothed normalized pointwise mutual information \citep{bouma2009normalized} with smoothing constant \mbox{$\varepsilon > 0$},
\begin{equation}
\label{eq:npmi}
w_{ij} = \mathrm{clip}\!\left(\frac{\ln\frac{p_{ij}+\varepsilon}{(p_i+\varepsilon)(p_j+\varepsilon)}}{-\ln(p_{ij}+\varepsilon)}, -1, 1\right),
\end{equation}
which is positive for pairs that occur together more often than chance.

We call a finding common when $p_i \ge \theta_{\mathrm{C}}$ and rare otherwise (excluding Normal).
The graph has two kinds of edges (Figure~\ref{fig:graph}).
Positive edges join pairs with $w_{ij} > \tau_+$ and at least $c_{\min}$ joint training studies across three strata, common--common ($E_{\mathrm{CC}}^+$), common--rare ($E_{\mathrm{CR}}^+$), and rare--rare ($E_{\mathrm{RR}}^+$), with union $E^+$.
Directed edges $E_{\mathrm{CR}}^{\to}$ are edges in $E_{\mathrm{CR}}^+$ with $w_{ht} > \tau_{\to}$, oriented by prevalence from common companion $h$ to rare finding $t$ to mark statistical (non-causal) associative risk.
To drop pairs rarely stated directly in text, both edge sets must pass the same thresholds on extracted training-report labels while keeping $w_{ij}$ and the prevalence split of $Y^{\mathrm{tr}}$.

For anatomical coupling, $\rho_{ij}$ is each positive edge's same-side rate across training reports stating one side per finding.
Pooled over the \paperValue{
}{27} positive edges with at least $c_{\min}$ such reports, the same-side share is \paperValue{
}{74}\% overall and \paperValue{
}{62}\% across separate sentences (versus roughly half if independent).
Appendix~\ref{app:graph} lists per-edge $\rho_{ij}$, directed edges, and cross-hospital correlations.\looseness=-1

\subsection{Report-to-Graph Mapping}
\label{sec:extractor}

Fourteen-observation labelers \citep{irvin2019chexpert,smit2020combining} omit most rare graph findings, so a deterministic rule-based extractor authored on development corpora maps reports onto all $K$ labels without learned parameters.

\paragraph{Findings.}
Each finding uses word patterns (such as \textit{effusion} and \textit{blunting of the costophrenic angle} for Pleural Effusion) matched on clinical clauses with ConText- and NegBio-style polarity rules \citep{harkema2009context,peng2018negbio}.
Negated, resolved, ruled-out, \textit{cannot be excluded}, device-removal, and indication mentions are excluded, whereas \textit{possible} or \textit{likely} mentions count as affirmed.
An affirmed mention sets $y_{n,k}=1$ on reference reports and $\hat{y}_{n,k}=1$ on generated reports.
Normal is set on non-empty reports that explicitly call the chest normal (even alongside an unhedged finding) or affirm no thoracic finding or other abnormality.

\paragraph{Location, severity, and comparison.}
For each present finding the extractor reads side, zone (upper, middle, or lower), severity (mild, moderate, or severe), and prior comparison (unchanged, worse, or better) from adjacent words.
Two reports disagree on an attribute of finding $k$ only when both state it and share no value (\textit{bilateral} overlaps \textit{left} and \textit{right}), so unstated attributes are not penalized.
We set $d^{\mathrm{loc}}_{n,k}=1$ for a side or zone disagreement and $d^{\mathrm{sev}}_{n,k}=1$ for a severity disagreement, and zero otherwise.
Appendix~\ref{app:extractor} summarizes the extraction rules, comparisons against a released entity recognizer and sentence encoder, and per-finding and per-attribute accuracy.\looseness=-1

\subsection{Corpus-Level Scores}
\label{sec:scoring}

Given $N$ paired vectors $\mathbf{y}_n$ and $\hat{\mathbf{y}}_n$, both main scores lie in $[0,1]$, where higher values indicate fewer failures on that axis.

\paragraph{Pair recovery (RadCoG-Rec).}
Corpus co-occurrence statistics stay unchanged when reports are permuted across patients, so we require both findings of a pair in the same study.
A finding counts as recovered when affirmed without a location or severity disagreement, $\tilde{y}_{n,k} = y_{n,k}\hat{y}_{n,k}(1-d^{\mathrm{loc}}_{n,k})(1-d^{\mathrm{sev}}_{n,k})$, and a pair is missed when either finding is not recovered.
Location counts here because linked findings often share a side ($\rho_{ij}$), whereas temporal comparison is omitted from single-image scoring and checked instead against single-report error counts.
For stratum $s$, over $E_s^*\subseteq E_s^+$ with $N_{ij}=\sum_{n=1}^N y_{n,i}y_{n,j} \ge m_{\mathrm{pos}}$ reference studies,
\begin{equation}
\label{eq:sfid}
R_s = \frac{\sum_{(i,j)\in E_s^*} w_{ij} \frac{1}{N_{ij}}\sum_{n=1}^N \tilde{y}_{n,i}\tilde{y}_{n,j}}{\sum_{(i,j)\in E_s^*} w_{ij}},
\end{equation}
and RadCoG-Rec ($R$) averages $R_s$ over non-empty strata (using $N_{ij}\ge 1$ if none reaches $m_{\mathrm{pos}}$) so frequent pairs cannot mask rare pairs.

\paragraph{False findings by association (RadCoG-Assoc).}
A generator driven by association rather than visual evidence predicts a rare finding $t$ more often when its companion $h$ is present.
For each $(h,t)\in E_{\mathrm{CR}}^{\to}$ and $b\in\{0,1\}$, let $n_{ht,b}$ count reference studies with $y_{n,h}{=}b$ and $y_{n,t}{=}0$, and let $\mathrm{FPR}_{ht,b} = \frac{1}{n_{ht,b}}\sum_{y_{n,h}=b,\,y_{n,t}=0}\hat{y}_{n,t}$ be the empirical false-positive rate (FPR) of $t$.
Because both rates are small, their difference stays near zero even under large relative jumps.
Over the subset $E_{\mathrm{CR}}^{\to *}$ of edges with $n_{ht,1}, n_{ht,0}\ge m_{\to}$, we pool the inverse risk ratio into RadCoG-Assoc ($A$) as in the Mantel--Haenszel estimator \citep{greenland1985estimation},
\begin{equation}
\label{eq:sdec}
A = \min\!\left(1, \frac{\sum_{(h,t)\in E_{\mathrm{CR}}^{\to *}} \omega_{ht}\,\mathrm{FPR}_{ht,0}}{\sum_{(h,t)\in E_{\mathrm{CR}}^{\to *}} \omega_{ht}\,\mathrm{FPR}_{ht,1}}\right),
\end{equation}
with $\omega_{ht} = w_{ht}\, n_{ht,1} n_{ht,0}/(n_{ht,1}+n_{ht,0})$.
The score is undefined below $m_{\mathrm{add}}$ target false rare additions on $E_{\mathrm{CR}}^{\to *}$, and otherwise equals $1$ when the denominator is zero.
A value of $0.25$ marks fourfold higher pooled false-rare rates next to companions, whereas $1.000$ marks no net excess pooled rate (opposite edge differences can offset).\looseness=-1

Matched Assoc controls for study complexity by stratifying Equation~\ref{eq:sdec} over non-Normal reference counts $c_n = \sum_{k\neq\nu} y_{n,k}$, unclipped.
It divides $\sum_{(h,t)\in E_{\mathrm{CR}}^{\to},\,c} \omega_{ht,c}\,\mathrm{FPR}_{ht,0,c}$ by $\sum_{(h,t)\in E_{\mathrm{CR}}^{\to},\,c} \omega_{ht,c}\,\mathrm{FPR}_{ht,1,c}$ across strata with $n_{ht,1,c},n_{ht,0,c}\ge 1$ and $\omega_{ht,c} = w_{ht}\, n_{ht,1,c} n_{ht,0,c}/(n_{ht,1,c}+n_{ht,0,c})$.

We keep both scores separate because one average hides which failure occurs.
An all-normal output scores zero on RadCoG-Rec with RadCoG-Assoc undefined, whereas an attribute-free all-positive output scores $1.000$ on both axes, so RadCoG is paired with precision-sensitive 26-label Macro-F1 across all evaluations.

\section{Experimental Setup}
\label{sec:setup}

\paragraph{Graph and extractor.}
The graph is estimated on 152,312 MIMIC-CXR training studies \citep{johnson2019mimic,johnson2019mimicjpg} with CXR-LT 2024 labels \citep{lin2025cxr}.
Setting $\theta_{\mathrm{C}}=0.05$, $\tau_+=0.05$, $\tau_{\to}=0.10$, $c_{\min}=20$, and $\varepsilon=10^{-6}$ yields 10 common and 15 rare findings, 74 positive edges (22 common--common, 20 common--rare, 32 rare--rare), and 7 directed edges, with $m_{\mathrm{pos}}=3$, $m_{\to}=5$, and $m_{\mathrm{add}}=20$, alongside 16 one-at-a-time alternatives across all eight thresholds.
Finding patterns were authored on non-test MIMIC-CXR, ReXGradient-160K (ReXGradient) \citep{zhang2025rexgradient}, Indiana University \citep{demner2016preparing}, and synthetic texts, and attribute rules on 650 RadGraph2 reports \citep{khanna2023radgraph2}.
No parameter or rule used the radiologist sets or the 406 clinician-labeled MIMIC-CXR test studies \citep{lin2025cxr}, where 26-label Macro-F1 is \paperValue{
}{0.773} (lowest on Enlarged Cardiomediastinum at \paperValue{
}{0.212} and Pneumonia at \paperValue{
}{0.255}), and excluding overlapping template phrasing leaves all conclusions unchanged.\looseness=-1

\paragraph{Perturbations and count-matched error swaps.}
Six label perturbations alter $\mathbf{y}_n$ on the 23,800 CXR-LT development studies (all normal, deleting rare findings, 0.30 independent dropout, permuting patients, and 0.75 rare additions beside companions or at random), compared against co-occurrence similarity $1 - \frac{1}{2|E_s^+|}\sum_{(i,j)\in E_s^+} |w_{ij}-\hat{w}_{ij}|$ averaged across $E^+$ strata.
Across 100 seeds, paired error swaps move single omissions from more-linked to less-linked findings or move a rare target addition from companion-present to companion-absent studies of equal size, holding per-study error counts and per-label counts fixed.
Text attribute checks swap \textit{left}--\textit{right} or severity (\textit{mild}--\textit{severe}, \textit{small}--\textit{large}) in \paperValue{
}{500} MIMIC-CXR and \paperValue{
}{1,250} ReXGradient validation reports.\looseness=-1

\paragraph{Models, cohorts, and metrics.}
We evaluate MAIRA-2 \citep{bannur2024maira2}, CheXagent-2-3B (CheXagent-2) \citep{chen2024chexagent}, CheXOne \citep{zhang2026chexone}, UniRG-CXR \citep{liu2026unirg}, MedGemma 1.5 4B (MedGemma 1.5) \citep{sellergren2026medgemma,sellergren2026medgemma15}, and Lingshu-7B \citep{xu2025lingshu} on one frontal image with greedy decoding up to 512 tokens, scoring Findings text including malformed outputs (prompts, runtime, and richer inputs are in Appendix~\ref{app:models}).
MIMIC-CXR has \paperValue{
}{2,020} test studies (\paperValue{
}{279} patients) and ReXGradient has \paperValue{
}{6,375} adult test studies (\paperValue{
}{4,486} patients), with MIMIC-CXR in training for five releases and CheXagent, and ReXGradient in CheXOne and UniRG-CXR.
We compare ROUGE-L, CIDEr, BERTScore, RadGraph F1, RaTEScore, RadCliQ-v1 (lower is better), and 26-label Macro-F1 \citep{vedantam2015cider,xu2025radeval}.\looseness=-1

\paragraph{Radiologists.}
Across 100 single reports in RadEvalX \citep{calamida2024radevalx}, 200 in ReXVal \citep{yu2023evaluating}, 624 in RadEvalExpert \citep{xu2025radeval}, and 200 in RadPref \citep{baharoon2026crimson}, we also compare BLEU-4, CheXbert similarity, BioLORD-2023-C cosine (BioLORD cosine) \citep{remy2024biolord}, non-Normal reference count (Findings in reference), non-Normal $\sum_{k\neq\nu} |y_{n,k}-\hat y_{n,k}|$ (Label differences), 26-label binary set F1 (26-label F1), extractor error count $E_n$, and per-report missed-pair and companion-addition scores ($M_n$ summing $w_{ij}$ over missed $E^+$ pairs and $F_n$ summing $w_{ht}$ over companion-present directed additions, tested via partial Spearman correlations controlling for $E_n$ and five-fold cross-validated linear regressions grouped by reference).
Lower-is-better scores are negated, and within-reference error ratios for the missed-pair and 15-label false-rare flags are pooled on ReXVal and RadEvalExpert with Mantel--Haenszel weights $n_1 n_0/(n_1+n_0)$.\looseness=-1

\section{Results}
\label{sec:results}

\begin{figure*}[t]
\centering
\includegraphics[width=\textwidth]{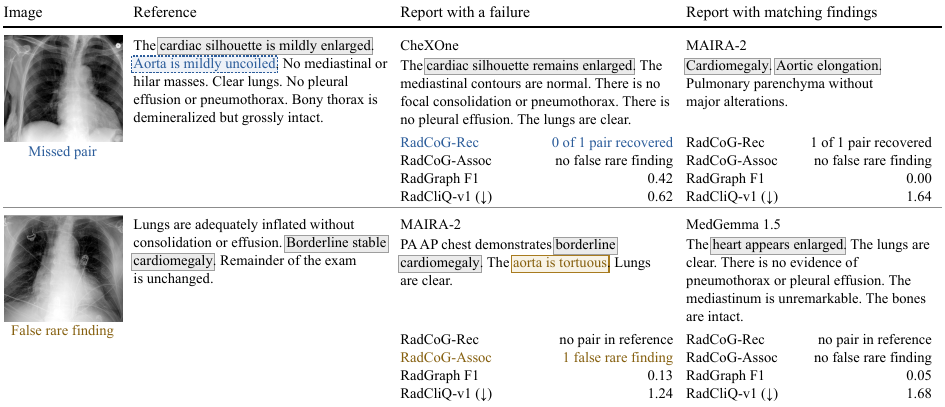}
\caption{Two generated reports on each of two ReXGradient studies, showing what RadCoG-Rec and RadCoG-Assoc count alongside RadGraph F1 and RadCliQ-v1. Gray shading marks shared findings, and colored outlines mark failures. Findings are compared as the extractor reads them.}
\label{fig:examples}
\end{figure*}

Overall metrics often score a report with a co-occurrence failure above one matching the reference findings (Figure~\ref{fig:examples}).
RadGraph F1 scores the failed versus matching report \paperValue{
}{0.42} versus \paperValue{
}{0.00} on the missed-pair study and \paperValue{
}{0.13} versus \paperValue{
}{0.05} on the false-rare study (RadCliQ-v1 scores \paperValue{
}{0.62} versus \paperValue{
}{1.64} and \paperValue{
}{1.24} versus \paperValue{
}{1.68}), as negative boilerplate outweighs synonyms such as \textit{aortic elongation}.
Across ReXGradient candidate pairs on the same study where one commits the failure and the other matches the reference, RadGraph F1 prefers the failed report in \paperValue{
}{26}\% of \paperValue{
}{1,444} missed-pair and \paperValue{
}{43}\% of \paperValue{
}{105} false-rare comparisons (\paperValue{
}{18}\% and \paperValue{
}{50}\% for RadCliQ-v1).\looseness=-1

\subsection{Each Score Isolates One Failure}
\label{sec:res_axes}

\begin{table}[t]
\centering\footnotesize\setlength{\tabcolsep}{2.2pt}
\begin{tabular}{@{}lcccc@{}}
\toprule
 & & & \multicolumn{2}{c}{RadCoG} \\
\cmidrule(l){4-5}
Alteration & Similarity & Macro-F1 & Rec & Assoc \\
\midrule
Unaltered & 0.985 & 1.000 & 1.000 & -- \\
\midrule
All normal & 0.566 & 0.008 & 0.000 & -- \\
Rare findings deleted & 0.846 & 0.412 & 0.333 & -- \\
Random omission & 0.978 & 0.820 & 0.496 & -- \\
\midrule
Exchanged patients & 0.985 & 0.099 & 0.034 & 1.000 \\
\midrule
Added by association & 0.947 & 0.808 & 1.000 & 0.069 \\
Added at random & 0.970 & 0.794 & 1.000 & 1.000 \\
\midrule
More-linked omission & 0.948 & 0.888 & 0.462 & -- \\
Less-linked omission & 0.970 & 0.888 & 0.734 & -- \\
\arrayrulecolor{black!35}\midrule[0.25pt]\arrayrulecolor{black}
Companion addition & 0.944 & 0.681 & 1.000 & 0.064 \\
No-companion addition & 0.938 & 0.681 & 1.000 & 1.000 \\
\bottomrule
\end{tabular}
\caption{Scores after six label alterations and two error-swap pairs at fixed label counts (100-seed medians, bottom block) on 23,800 MIMIC-CXR development studies. Similarity is co-occurrence similarity, Rec is RadCoG-Rec, and Assoc is RadCoG-Assoc. A dash marks fewer than 20 target false rare additions.}
\label{tab:axes}
\end{table}

RadCoG-Rec falls when findings are removed or permuted and stays at one under additions, whereas RadCoG-Assoc falls only when rare findings are added beside companions (Table~\ref{tab:axes}).
Companion rare additions lower RadCoG-Assoc to \paperValue{
}{0.069} versus \paperValue{
}{1.000} for equal random additions while Macro-F1 stays near \paperValue{
}{0.808} and \paperValue{
}{0.794} (\paperValue{
}{0.065} versus \paperValue{
}{0.910} at \paperValue{
}{0.976} Macro-F1 under probability \paperValue{
}{0.01}).
Deleting rare findings lowers RadCoG-Rec to \paperValue{
}{0.333}, 30\% independent omission lowers it to \paperValue{
}{0.496} ($0.70^2=0.49$), and permuting patients leaves co-occurrence similarity at \paperValue{
}{0.985} while dropping RadCoG-Rec to \paperValue{
}{0.034}.

Swapping errors across matched studies at identical per-study and per-label error counts across 100 seeds confirms that graph placement alone drives both scores (Table~\ref{tab:axes}, bottom).
Each omission seed pairs studies sharing two findings (14,095 qualifying studies) and raises median RadCoG-Rec from 0.462 to 0.734 (median paired gain 0.270) at 0.888 Macro-F1 (0.489 to 0.767 in template text). Each addition seed pairs equal-sized studies differing in companion presence (19,780 qualifying studies) and raises median RadCoG-Assoc from 0.064 to 1.000 (median gain 0.936) at 0.681 Macro-F1 (0.163 to 1.000 in template text).
On validation reports, side swaps lower RadCoG-Rec to \paperValue{
}{0.696} and \paperValue{
}{0.595}, and severity swaps to \paperValue{
}{0.784} and \paperValue{
}{0.735}, while presence-only recovery stays at one.

\begin{table*}[t]
\centering\footnotesize\setlength{\tabcolsep}{3.4pt}
\begin{tabular}{@{}lccccccccc@{}}
\toprule
 &  &  &  &  &  &  &  & \multicolumn{2}{c}{RadCoG} \\
\cmidrule(lr){9-10}
Model & ROUGE-L & CIDEr & BERTS. & RadGraph & RaTE & RadCliQ-v1 $\downarrow$ & Macro-F1 & Rec $\uparrow$ & Assoc $\uparrow$ \\
\midrule
\multicolumn{10}{@{}l}{\textit{MIMIC-CXR}} \\
MedGemma 1.5 & 0.180 & 0.044 & 0.074 & 0.154 & 0.547 & 1.801 & 0.240 & \textbf{0.213} & 0.634 \\
Lingshu-7B & 0.218 & 0.078 & 0.203 & 0.146 & 0.517 & 1.624 & 0.136 & 0.029 & \underline{0.833} \\
\arrayrulecolor{black!35}\midrule[0.25pt]\arrayrulecolor{black}
MAIRA-2 & 0.170 & 0.060 & 0.163 & 0.121 & 0.497 & 1.709 & 0.257 & 0.157 & 0.559 \\
CheXagent-2 & 0.255 & \underline{0.143} & 0.252 & 0.208 & 0.556 & 1.366 & \underline{0.309} & 0.151 & \textbf{1.000} \\
CheXOne$^\dagger$ & \underline{0.261} & 0.134 & \underline{0.289} & \textbf{0.245} & \underline{0.569} & \underline{1.202} & 0.267 & 0.176 & 0.632 \\
UniRG-CXR$^\dagger$ & \textbf{0.278} & \textbf{0.220} & \textbf{0.290} & \underline{0.244} & \textbf{0.586} & \textbf{1.199} & \textbf{0.311} & \underline{0.206} & 0.534 \\
\midrule
\multicolumn{10}{@{}l}{\textit{ReXGradient}} \\
MedGemma 1.5 & 0.204 & 0.061 & 0.149 & 0.211 & 0.592 & 1.487 & 0.215 & 0.141 & \textbf{0.615} \\
Lingshu-7B & 0.237 & 0.160 & 0.253 & 0.171 & 0.558 & 1.373 & 0.146 & 0.040 & 0.410 \\
\arrayrulecolor{black!35}\midrule[0.25pt]\arrayrulecolor{black}
MAIRA-2 & 0.165 & 0.068 & 0.190 & 0.114 & 0.461 & 1.564 & 0.247 & 0.083 & 0.327 \\
CheXagent-2 & 0.212 & 0.179 & 0.234 & 0.153 & 0.536 & 1.421 & \underline{0.326} & \underline{0.174} & \underline{0.465} \\
CheXOne$^\dagger$ & \underline{0.289} & \textbf{0.305} & \textbf{0.343} & \textbf{0.241} & \underline{0.597} & \textbf{1.056} & 0.263 & 0.140 & 0.355 \\
UniRG-CXR$^\dagger$ & \textbf{0.294} & \underline{0.263} & \underline{0.333} & \underline{0.229} & \textbf{0.612} & \underline{1.091} & \textbf{0.348} & \textbf{0.191} & 0.423 \\
\bottomrule
\end{tabular}
\caption{Six public models on one frontal image (thin rule separates general and chest X-ray models). BERTS.\ is BERTScore, RadGraph is RadGraph F1, and RaTE is RaTEScore. $^\dagger$ marks ReXGradient training. Best in bold, second best underlined, per column.}
\label{tab:models}
\end{table*}

\begin{figure*}[t]
\centering
\includegraphics[width=\textwidth]{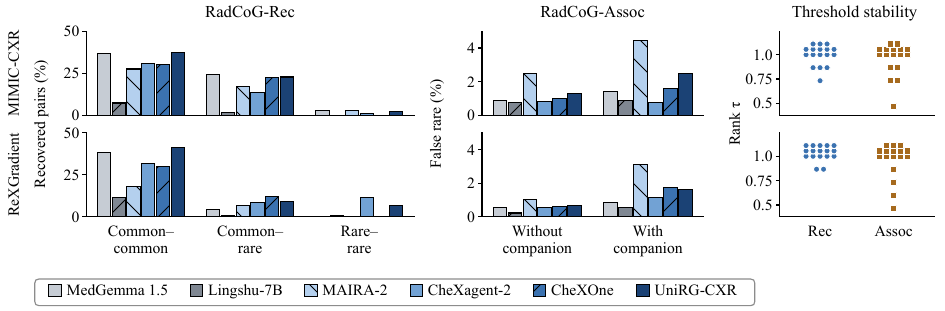}
\caption{RadCoG-Rec, RadCoG-Assoc, and threshold rank stability across six models (general models in gray). Pair recovery requires both findings without location or severity errors, false rare findings compare companion presence, and right panels show rank $\tau$ across 17 threshold settings.}
\label{fig:axes}
\end{figure*}

\subsection{Current Models Show Both Failures}
\label{sec:res_models}

Every model recovers common--common pairs most often on both cohorts (Figure~\ref{fig:axes}).
On MIMIC-CXR, MedGemma 1.5 leads on RadCoG-Rec yet ranks last on RadCliQ-v1 (Table~\ref{tab:models}), missing \paperValue{
}{63}\% of common--common, \paperValue{
}{76}\% of common--rare, and \paperValue{
}{97}\% of rare--rare pairs.
On ReXGradient, CheXOne and UniRG-CXR top conventional metrics yet miss over 93\% of rare--rare pairs, and CheXOne trails CheXagent-2 on RadCoG-Rec (0.140 versus 0.174).
Attributes flip MIMIC-CXR rank, as UniRG-CXR leads MedGemma 1.5 on presence-only recovery (\paperValue{
}{0.248} versus \paperValue{
}{0.227}) yet trails with location and severity (\paperValue{
}{0.206} versus \paperValue{
}{0.213}).

Five models on ReXGradient score \paperValue{
}{0.327} to \paperValue{
}{0.465} on primary RadCoG-Assoc (two to three times higher pooled rates with companions), and five on MIMIC-CXR score below 1.000 down to 0.534 (pooled companion rates at most \paperValue{
}{4.4}\%).
Count-stratified Matched Assoc scores \paperValue{
}{0.996} versus \paperValue{
}{0.592} under count-proportional random additions and leaves four models per cohort adding rare findings \paperValue{
}{1.8} to \paperValue{
}{3.0} times as often with companions, with 95\% bootstrap intervals in Table~\ref{tab:app_vlm_ci}.
Lingshu-7B ranks second on MIMIC-CXR RadCoG-Assoc (\paperValue{
}{0.833}) yet last on RadCoG-Rec (\paperValue{
}{0.029}).
Across 17 configurations of all eight thresholds, common--common recovery stays highest in all 204 model--cohort runs, and 12 to 15 settings per panel preserve exact ranking ($\tau=1.000$, stacked in rows of five at the top of Figure~\ref{fig:axes}). The lowest agreement falls to 0.733 and 0.867 on Rec and to 0.467 on Assoc at $\theta_{\mathrm{C}}=0.07$, whereas varying $m_{\to}$ and $m_{\mathrm{add}}$ leaves all cohort scores unchanged.

\begin{figure}[t]
\centering
\includegraphics[width=\columnwidth]{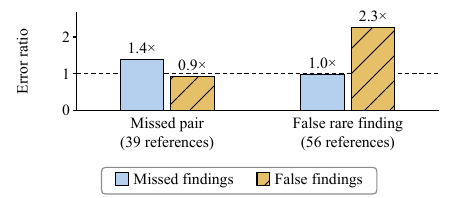}
\caption{Radiologist error ratios in flagged versus unflagged reports on the same reference in ReXVal and RadEvalExpert, with informative reference counts in parentheses. Missed findings are omitted or wrong in location or severity. The dashed line marks parity.}
\label{fig:flags}
\end{figure}

\begin{table*}[t]
\centering\footnotesize
\begin{tabular}{@{}lcccccccc@{}}
\toprule
 & \multicolumn{2}{c}{RadEvalX} & \multicolumn{2}{c}{ReXVal} & \multicolumn{2}{c}{RadEvalExpert} & \multicolumn{2}{c}{RadPref} \\
\cmidrule(lr){2-3}\cmidrule(lr){4-5}\cmidrule(lr){6-7}\cmidrule(lr){8-9}
Metric & All & Abnormal & All & Abnormal & All & Abnormal & All & Abnormal \\
\midrule
BLEU-4 & 0.137 & 0.045 & 0.430 & 0.246 & 0.119 & 0.133 & 0.398 & 0.538 \\
ROUGE-L & 0.205 & 0.167 & 0.479 & 0.285 & 0.024 & 0.058 & 0.407 & 0.528 \\
BERTScore & 0.185 & 0.086 & 0.537 & 0.404 & 0.123 & 0.125 & 0.429 & 0.508 \\
CheXbert similarity & 0.317 & 0.266 & 0.455 & 0.242 & 0.177 & 0.081 & 0.446 & 0.491 \\
RadGraph F1 & 0.119 & 0.031 & 0.535 & 0.458 & $-$0.042 & $-$0.015 & 0.438 & \underline{0.542} \\
RaTEScore & 0.177 & 0.124 & 0.504 & 0.370 & 0.055 & 0.039 & 0.444 & 0.523 \\
RadCliQ-v1 & 0.277 & 0.197 & \underline{0.630} & \underline{0.520} & 0.128 & 0.094 & 0.470 & \textbf{0.552} \\
BioLORD cosine & 0.227 & 0.174 & 0.544 & 0.392 & 0.106 & 0.136 & 0.422 & 0.446 \\
\midrule
Findings in reference & 0.556 & 0.367 & 0.593 & 0.436 & 0.370 & 0.253 & 0.101 & 0.004 \\
Label differences & \underline{0.559} & \underline{0.433} & 0.551 & 0.431 & \underline{0.438} & \underline{0.291} & \underline{0.516} & 0.474 \\
26-label F1 & 0.515 & 0.022 & 0.422 & 0.225 & 0.090 & $-$0.136 & \textbf{0.585} & \textbf{0.552} \\
\midrule
Extractor error count & \textbf{0.617} & \textbf{0.441} & \textbf{0.737} & \textbf{0.667} & \textbf{0.533} & \textbf{0.422} & 0.464 & 0.420 \\
\bottomrule
\end{tabular}
\caption{Kendall $\tau$ between metrics and radiologists on four sets. Radiologists counted errors, or rated reports on RadPref. Abnormal excludes normal references. The middle rows use only the 26 labels, and the last row uses all extracted errors. Best in bold, second best underlined, per column.}
\label{tab:radiologist}
\end{table*}

\subsection{Radiologists Count More Errors in Flagged Reports}
\label{sec:res_reader}

Each flag tracks its target error (Figure~\ref{fig:flags}), where radiologists' missed findings combine omission, location, and severity counts to match RadCoG-Rec while false findings count false predictions directly.
Under the missed-pair flag, radiologists count \paperValue{
}{1.4} times as many missed findings as in unflagged reports on the same reference (\paperValue{
}{1.5} on \paperValue{
}{28} RadEvalExpert and \paperValue{
}{1.1} on \paperValue{
}{11} ReXVal references) without more false findings, and \paperValue{
}{2.3} times as many false findings under the false-rare flag without more missed ones (subtypes in Appendix~\ref{app:models}).
With only \paperValue{
}{16} companion-adjacent false rare additions across these sets, the 15-label flag tests rare-addition detection generally rather than directed RadCoG-Assoc alone.

\subsection{Extracted Errors Agree with Radiologists}
\label{sec:res_instance}

Under the six ReXVal categories \citep{yu2023evaluating}, report $n$ has extractor error count
\begin{equation}
\label{eq:count}
E_n = \sum_{k\in\mathcal{K}_{\mathrm{ext}}} \bigl( |y_{n,k}-\hat y_{n,k}| + y_{n,k}\hat y_{n,k}\,d_{n,k} \bigr),
\end{equation}
spanning the 24 findings, unlisted abnormalities ($d_{n,k}=0$), and device types (excluding Normal), with $d_{n,k} = d^{\mathrm{loc}}_{n,k}+d^{\mathrm{sev}}_{n,k}+d^{\mathrm{cmp}}_{n,k}$ and $d^{\mathrm{cmp}}_{n,k}=1$ for an added, mismatched, or omitted change (\textit{worse} or \textit{better}) comparison.\looseness=-1

Extractor error count $E_n$ leads Table~\ref{tab:radiologist} across all three error-count sets ($\tau=\paperValue{
}{0.617}$, \paperValue{
}{0.737}, and \paperValue{
}{0.533}), whereas 26-label F1 leads on preference-rated RadPref (\paperValue{
}{0.585}) because proportion-based F1 rewards relative overlap, whereas error counts grow with reference complexity (Findings in reference reaches \paperValue{
}{0.556}--\paperValue{
}{0.593}) and Label differences omits location, severity, and comparison errors.
Within the same reference, $E_n$ orders \paperValue{
}{72.9}\% of ReXVal and \paperValue{
}{68.8}\% of RadEvalExpert pairs ahead of all baselines (\paperValue{
}{79.1}\% behind \paperValue{
}{82.6}\% RaTEScore on RadPref in Table~\ref{tab:app_ci}), and attributes $d_{n,k}$ raise $\tau$ from \paperValue{
}{0.626} to \paperValue{
}{0.737} on ReXVal (\paperValue{
}{36.6}\% attribute errors) and from \paperValue{
}{0.512} to \paperValue{
}{0.533} on RadEvalExpert.\looseness=-1

Because RadCoG-Rec and RadCoG-Assoc aggregate across studies and no candidate subset reaches 20 target additions for RadCoG-Assoc, we test per-report missed-pair ($M_n$) and companion-addition ($F_n$) scores.
Controlling for extractor error count $E_n$ leaves near-zero partial Spearman correlations on all three error-count sets (0.009 to 0.106 for $M_n$ and 0.021 for $F_n$ on RadEvalExpert, with all 95\% intervals spanning zero in Table~\ref{tab:app_ci}, as only 17 of 924 reports have $F_n>0$).
Adding $(M_n, F_n)$ to $E_n$ in five-fold linear regressions changes mean absolute error by $-0.030$ ($[-0.174, 0.098]$) on RadEvalX, $0.001$ ($[-0.033, 0.032]$) on ReXVal, and $-0.005$ ($[-0.036, 0.020]$) on RadEvalExpert, confirming that single-report reader totals reflect overall error count ($E_n$) while RadCoG diagnoses corpus co-occurrence patterns.\looseness=-1

\section{Conclusion}
\label{sec:conclusion}

We introduce RadCoG, a corpus-level diagnostic metric that evaluates chest X-ray report generators on a finding co-occurrence graph.
A single overall score hides whether a generator omits linked findings or adds rare findings beside common companions.
With a deterministic attribute-aware extractor, RadCoG separates both failures into corpus scores whose count-matched error swaps isolate error placement and whose report flags match radiologist error types.
Public vision-language models consistently miss rare pairs more often than common pairs across graph thresholds, and most add rare findings more often next to companions.
Pairing corpus co-occurrence decomposition with per-report error counts separates systematic associative failures from overall report error totals.\looseness=-1

\section*{Limitations}

RadCoG scores English reports over a fixed thoracic vocabulary, so unlisted abnormalities and self-contradictions remain unscored.
Location and severity are compared only when both reports state them, which favors brief generators.
One rule-based extractor reads both reports and was audited with the same assistant models that wrote synthetic test sentences, which can leave shared extraction bias.
RadCoG-Assoc requires enough false rare findings across a corpus to estimate conditional rates, which precludes single-report grading.
The metric is not validated in clinical use, so high scores do not certify patient care.\par\vspace{0pt plus 1fill}

\section*{Ethical Considerations}

All datasets are de-identified, and datasets, models, and tools were used under their licenses.
MIMIC-CXR, MIMIC-CXR-JPG, CXR-LT 2024, RadGraph2, LUNGUAGE, and ReXVal are distributed by PhysioNet \citep{goldberger2000physiobank} for credentialed users, and PhysioNet distributes RadEvalX openly under CC BY-NC-SA 4.0.
Outside PhysioNet, ReXGradient-160K was accessed under its non-commercial research agreement, CheXpert Plus \citep{chambon2024chexpertplus} under the Stanford AIMI research agreement, PadChest-GR \citep{decastro2025padchestgr,bustos2020padchest} under its academic research license, and the Indiana University collection \citep{demner2016preparing} and NIH ChestX-ray14 \citep{wang2017chestxray8} as public research collections.
RadEval, RadEvalExpert, and the RadPref repository carry the MIT license (with underlying references governed by MIMIC-CXR, CheXpert Plus, and ReXGradient-160K terms), and RaTE-Eval carries CC BY 4.0.
CheXagent-2, Lingshu-7B, and RaTE-NER-Deberta carry the MIT license, BioLORD-2023-C carries MIT alongside UMLS and SNOMED CT terms, and UniRG-CXR carries Apache 2.0.
CheXOne is used under CC BY-NC 4.0, MAIRA-2 under the Microsoft Research License for non-commercial research, and MedGemma 1.5 under the Health AI Developer Foundations terms.
Figure~\ref{fig:overview} shows a public ChestX-ray14 image \citep{wang2017chestxray8}, and Figure~\ref{fig:examples} shows de-identified ReXGradient-160K studies from Gradient Health. 
We redistribute no reports or weights and recruited no annotators.

\section*{Acknowledgments}

AI assistants were used for software and editing.
The authors take full responsibility for all content.

\bibliography{custom}

\begin{thebibliography}{50}
\providecommand{\natexlab}[1]{#1}

\bibitem[{Baharoon et~al.(2026)Baharoon, Heintz, Raissi, Alabbad, Alhammad,
  AlOmaish, Kim, Banerjee, and Rajpurkar}]{baharoon2026crimson}
Mohammed Baharoon, Thibault Heintz, Siavash Raissi, Mahmoud Alabbad, Mona
  Alhammad, Hassan AlOmaish, Sung~Eun Kim, Oishi Banerjee, and Pranav
  Rajpurkar. 2026.
\newblock \href {https://doi.org/10.1007/978-3-032-38059-3_10} {Crimson: A
  clinically-grounded llm-based metric for generative radiology report
  evaluation}.
\newblock In \emph{Medical Image Computing and Computer Assisted Intervention
  -- MICCAI 2026}, Lecture Notes in Computer Science, pages 98--107. Springer
  Nature Switzerland.

\bibitem[{Bannur et~al.(2024)Bannur, Bouzid, Castro, Schwaighofer, Thieme,
  Bond-Taylor, Ilse, P\'{e}rez-Garc\'{i}a, Salvatelli, Sharma, Meissen, Ranjit,
  Srivastav, Gong, Codella, Falck, Oktay, Lungren, Wetscherek, Alvarez-Valle,
  and Hyland}]{bannur2024maira2}
Shruthi Bannur, Kenza Bouzid, Daniel~C. Castro, Anton Schwaighofer, Anja
  Thieme, Sam Bond-Taylor, Maximilian Ilse, Fernando P\'{e}rez-Garc\'{i}a,
  Valentina Salvatelli, Harshita Sharma, Felix Meissen, Mercy Ranjit, Shaury
  Srivastav, Julia Gong, Noel C.~F. Codella, Fabian Falck, Ozan Oktay,
  Matthew~P. Lungren, Maria~Teodora Wetscherek, and 2 others. 2024.
\newblock \href {https://arxiv.org/abs/2406.04449} {Maira-2: Grounded radiology
  report generation}.
\newblock \emph{Preprint}, arXiv:2406.04449.

\bibitem[{Boag et~al.(2020)Boag, Hsu, Mcdermott, Berner, Alesentzer, and
  Szolovits}]{boag2020baselines}
William Boag, Tzu-Ming~Harry Hsu, Matthew Mcdermott, Gabriela Berner, Emily
  Alesentzer, and Peter Szolovits. 2020.
\newblock \href {https://proceedings.mlr.press/v116/boag20a.html} {Baselines
  for chest x-ray report generation}.
\newblock In \emph{Machine Learning for Health Workshop}, volume 116 of
  \emph{Proceedings of Machine Learning Research}, pages 126--140. PMLR.

\bibitem[{Bouma(2009)}]{bouma2009normalized}
Gerlof Bouma. 2009.
\newblock Normalized (pointwise) mutual information in collocation extraction.
\newblock \emph{Proceedings of the Biennial GSCL Conference 2009}.

\bibitem[{Bustos et~al.(2020)Bustos, Pertusa, Salinas, and de~la
  Iglesia-Vay\'{a}}]{bustos2020padchest}
Aurelia Bustos, Antonio Pertusa, Jose-Maria Salinas, and Maria de~la
  Iglesia-Vay\'{a}. 2020.
\newblock \href {https://doi.org/10.1016/j.media.2020.101797} {Padchest: A
  large chest x-ray image dataset with multi-label annotated reports}.
\newblock \emph{Medical Image Analysis}, 66:101797.

\bibitem[{Calamida et~al.(2024)Calamida, Nooralahzadeh, Rohanian, Nishio,
  Fujimoto, and Krauthammer}]{calamida2024radevalx}
Amos~Rubin Calamida, Farhad Nooralahzadeh, Morteza Rohanian, Mizuho Nishio,
  Koji Fujimoto, and Michael Krauthammer. 2024.
\newblock \href {https://doi.org/10.13026/tp88-q278} {Radiology report
  generation models evaluation dataset for chest x-rays (radevalx)}.

\bibitem[{Chambon et~al.(2024)Chambon, Delbrouck, Sounack, Huang, Chen, Varma,
  Truong, Chuong, and Langlotz}]{chambon2024chexpertplus}
Pierre Chambon, Jean-Benoit Delbrouck, Thomas Sounack, Shih-Cheng Huang,
  Zhihong Chen, Maya Varma, Steven~QH Truong, Chu~The Chuong, and Curtis~P.
  Langlotz. 2024.
\newblock \href {https://arxiv.org/abs/2405.19538} {Chexpert plus: Augmenting a
  large chest x-ray dataset with text radiology reports, patient demographics
  and additional image formats}.
\newblock \emph{Preprint}, arXiv:2405.19538.

\bibitem[{Chen et~al.(2024)Chen, Varma, Delbrouck, Paschali, Blankemeier, Veen,
  Valanarasu, Youssef, Cohen, Reis, Tsai, Johnston, Olsen, Abraham, Gatidis,
  Chaudhari, and Langlotz}]{chen2024chexagent}
Zhihong Chen, Maya Varma, Jean-Benoit Delbrouck, Magdalini Paschali, Louis
  Blankemeier, Dave~Van Veen, Jeya Maria~Jose Valanarasu, Alaa Youssef,
  Joseph~Paul Cohen, Eduardo~Pontes Reis, Emily Tsai, Andrew Johnston, Cameron
  Olsen, Tanishq~Mathew Abraham, Sergios Gatidis, Akshay~S Chaudhari, and
  Curtis Langlotz. 2024.
\newblock \href {https://openreview.net/forum?id=P3LOmrZWGR} {Chexagent:
  Towards a foundation model for chest x-ray interpretation}.
\newblock In \emph{AAAI 2024 Spring Symposium on Clinical Foundation Models}.

\bibitem[{Corbi\`{e}re et~al.(2026)Corbi\`{e}re, Machado, Callard, Charley,
  Floch, Willemink, Manceron, and Dancette}]{corbiere2026radmatch}
Charles Corbi\`{e}re, L\'{e}o Machado, Baptiste Callard, Aubin Charley,
  Korentin~Le Floch, Martin~J. Willemink, Pierre Manceron, and Corentin
  Dancette. 2026.
\newblock \href {https://arxiv.org/abs/2609.01470} {Radmatch: Auditable
  radiology report evaluation via finding-level matching}.
\newblock \emph{Preprint}, arXiv:2609.01470.

\bibitem[{de~Castro et~al.(2025)de~Castro, Bustos, Bannur, Hyland, Bouzid,
  Wetscherek, S\'{a}nchez-Valverde, Jaques-P\'{e}rez, P\'{e}rez-Rodr\'{i}guez,
  Takeda, Salinas-Serrano, Alvarez-Valle, Galant-Herrero, and
  Pertusa}]{decastro2025padchestgr}
D.~C. de~Castro, A.~Bustos, S.~Bannur, S.~L. Hyland, K.~Bouzid, M.~T.
  Wetscherek, M.~D. S\'{a}nchez-Valverde, L.~Jaques-P\'{e}rez,
  L.~P\'{e}rez-Rodr\'{i}guez, K.~Takeda, J.~M. Salinas-Serrano,
  J.~Alvarez-Valle, J.~Galant-Herrero, and A.~Pertusa. 2025.
\newblock \href {https://doi.org/10.1056/aidbp2401120} {Padchest-gr: A
  bilingual chest x-ray dataset for grounded radiology report generation}.
\newblock \emph{NEJM AI}, 2(7):AIdbp2401120.

\bibitem[{DeGrave et~al.(2021)DeGrave, Janizek, and Lee}]{degrave2021ai}
Alex~J. DeGrave, Joseph~D. Janizek, and Su-In Lee. 2021.
\newblock \href {https://doi.org/10.1038/s42256-021-00338-7} {Ai for
  radiographic covid-19 detection selects shortcuts over signal}.
\newblock \emph{Nature Machine Intelligence}, 3(7):610--619.

\bibitem[{Delbrouck et~al.(2024)Delbrouck, Chambon, Chen, Varma, Johnston,
  Blankemeier, Veen, Bui, Truong, and Langlotz}]{delbrouck2024radgraphxl}
Jean-Benoit Delbrouck, Pierre Chambon, Zhihong Chen, Maya Varma, Andrew
  Johnston, Louis Blankemeier, Dave~Van Veen, Tan Bui, Steven Truong, and
  Curtis Langlotz. 2024.
\newblock \href {https://doi.org/10.18653/v1/2024.findings-acl.765}
  {Radgraph-xl: A large-scale expert-annotated dataset for entity and relation
  extraction from radiology reports}.
\newblock In \emph{Findings of the Association for Computational Linguistics:
  ACL 2024}, pages 12902--12915. Association for Computational Linguistics.

\bibitem[{Demner-Fushman et~al.(2016)Demner-Fushman, Kohli, Rosenman, Shooshan,
  Rodriguez, Antani, Thoma, and McDonald}]{demner2016preparing}
D.~Demner-Fushman, M.~D. Kohli, M.~B. Rosenman, S.~E. Shooshan, L.~Rodriguez,
  S.~Antani, G.~R. Thoma, and C.~J. McDonald. 2016.
\newblock \href {https://doi.org/10.1093/jamia/ocv080} {Preparing a collection
  of radiology examinations for distribution and retrieval}.
\newblock \emph{Journal of the American Medical Informatics Association :
  JAMIA}, 23(2):304--310.

\bibitem[{Endo et~al.(2021)Endo, Krishnan, Krishna, Ng, and
  Rajpurkar}]{endo2021retrieval}
Mark Endo, Rayan Krishnan, Viswesh Krishna, Andrew~Y. Ng, and Pranav Rajpurkar.
  2021.
\newblock \href {https://proceedings.mlr.press/v158/endo21a.html}
  {Retrieval-based chest x-ray report generation using a pre-trained
  contrastive language-image model}.
\newblock In \emph{Machine Learning for Health}, volume 158 of
  \emph{Proceedings of Machine Learning Research}, pages 209--219. PMLR.

\bibitem[{Goldberger et~al.(2000)Goldberger, Amaral, Glass, Hausdorff, Ivanov,
  Mark, Mietus, Moody, Peng, and Stanley}]{goldberger2000physiobank}
Ary~L. Goldberger, Luis A.~N. Amaral, Leon Glass, Jeffrey~M. Hausdorff,
  Plamen~Ch. Ivanov, Roger~G. Mark, Joseph~E. Mietus, George~B. Moody,
  Chung-Kang Peng, and H.~Eugene Stanley. 2000.
\newblock \href {https://doi.org/10.1161/01.cir.101.23.e215} {Physiobank,
  physiotoolkit, and physionet: Components of a new research resource for
  complex physiologic signals}.
\newblock \emph{Circulation}, 101(23).

\bibitem[{Greenland and Robins(1985)}]{greenland1985estimation}
Sander Greenland and James~M. Robins. 1985.
\newblock \href {https://doi.org/10.2307/2530643} {Estimation of a common
  effect parameter from sparse follow-up data}.
\newblock \emph{Biometrics}, 41(1):55.

\bibitem[{Harkema et~al.(2009)Harkema, Dowling, Thornblade, and
  Chapman}]{harkema2009context}
Henk Harkema, John~N. Dowling, Tyler Thornblade, and Wendy~W. Chapman. 2009.
\newblock \href {https://doi.org/10.1016/j.jbi.2009.05.002} {Context: An
  algorithm for determining negation, experiencer, and temporal status from
  clinical reports}.
\newblock \emph{Journal of Biomedical Informatics}, 42(5):839--851.

\bibitem[{He et~al.(2023)He, Gao, and Chen}]{he2023debertav3}
Pengcheng He, Jianfeng Gao, and Weizhu Chen. 2023.
\newblock \href {https://openreview.net/forum?id=sE7-XhLxHA} {Debertav3:
  Improving deberta using electra-style pre-training with gradient-disentangled
  embedding sharing}.
\newblock In \emph{International Conference on Learning Representations}.

\bibitem[{Holste et~al.(2022)Holste, Wang, Jiang, Shen, Shih, Summers, Peng,
  and Wang}]{holste2022long}
Gregory Holste, Song Wang, Ziyu Jiang, Thomas~C. Shen, George Shih, Ronald~M.
  Summers, Yifan Peng, and Zhangyang Wang. 2022.
\newblock \href {https://doi.org/10.1007/978-3-031-17027-0_3} {Long-tailed
  classification of thorax diseases on chest x-ray: A new benchmark study}.
\newblock In \emph{DALI@MICCAI}, pages 22--32.

\bibitem[{Holste et~al.(2024)Holste, Zhou, Wang, Jaiswal, Lin, Zhuge, Yang,
  Kim, Nguyen-Mau, Tran, Jeong, Park, Ryu, Hong, Verma, Yamagishi, Kim, Seo,
  Kang, Celi, Lu, Summers, Shih, Wang, and Peng}]{holste2024towards}
Gregory Holste, Yiliang Zhou, Song Wang, Ajay Jaiswal, Mingquan Lin, Sherry
  Zhuge, Yuzhe Yang, Dongkyun Kim, Trong-Hieu Nguyen-Mau, Minh-Triet Tran,
  Jaehyup Jeong, Wongi Park, Jongbin Ryu, Feng Hong, Arsh Verma, Yosuke
  Yamagishi, Changhyun Kim, Hyeryeong Seo, Myungjoo Kang, and 6 others. 2024.
\newblock \href {https://doi.org/10.1016/j.media.2024.103224} {Towards
  long-tailed, multi-label disease classification from chest x-ray: Overview of
  the cxr-lt challenge}.
\newblock \emph{Medical Image Analysis}, 97:103224.

\bibitem[{Huang et~al.(2024)Huang, Banerjee, Wu, Reis, and
  Rajpurkar}]{huang2024fineradscore}
Alyssa Huang, Oishi Banerjee, Kay Wu, Eduardo~Pontes Reis, and Pranav
  Rajpurkar. 2024.
\newblock \href {https://proceedings.mlr.press/v252/huang24a.html}
  {Fineradscore: A radiology report line-by-line evaluation technique
  generating corrections with severity scores}.
\newblock In \emph{Machine Learning for Healthcare Conference}.

\bibitem[{Irvin et~al.(2019)Irvin, Rajpurkar, Ko, Yu, Ciurea-Ilcus, Chute,
  Marklund, Haghgoo, Ball, Shpanskaya, Seekins, Mong, Halabi, Sandberg, Jones,
  Larson, Langlotz, Patel, Lungren, and Ng}]{irvin2019chexpert}
Jeremy Irvin, Pranav Rajpurkar, Michael Ko, Yifan Yu, Silviana Ciurea-Ilcus,
  Christopher Chute, Henrik Marklund, Behzad Haghgoo, Robyn~L. Ball, Katie~S.
  Shpanskaya, Jayne Seekins, David~A. Mong, Safwan~S. Halabi, Jesse~K.
  Sandberg, Ricky Jones, David~B. Larson, Curtis~P. Langlotz, Bhavik~N. Patel,
  Matthew~P. Lungren, and Andrew~Y. Ng. 2019.
\newblock \href {https://doi.org/10.1609/aaai.v33i01.3301590} {Chexpert: A
  large chest radiograph dataset with uncertainty labels and expert
  comparison}.
\newblock In \emph{AAAI Conference on Artificial Intelligence}, pages 590--597.

\bibitem[{Jain et~al.(2021)Jain, Agrawal, Saporta, Truong, Duong, Bui, Chambon,
  Zhang, Lungren, Ng, Langlotz, and Rajpurkar}]{jain2021radgraph}
Saahil Jain, Ashwin Agrawal, Adriel Saporta, Steven Q.~H. Truong, Du~Nguyen
  Duong, Tan Bui, Pierre~J. Chambon, Yuhao Zhang, Matthew~P. Lungren, Andrew~Y.
  Ng, Curtis~P. Langlotz, and Pranav Rajpurkar. 2021.
\newblock \href
  {https://datasets-benchmarks-proceedings.neurips.cc/paper/2021/hash/c8ffe9a587b126f152ed3d89a146b445-Abstract-round1.html}
  {Radgraph: Extracting clinical entities and relations from radiology
  reports}.
\newblock In \emph{NeurIPS Datasets and Benchmarks}.

\bibitem[{Johnson et~al.(2019{\natexlab{a}})Johnson, Pollard, Berkowitz,
  Greenbaum, Lungren, Deng, Mark, and Horng}]{johnson2019mimic}
Alistair E.~W. Johnson, Tom~J. Pollard, Seth~J. Berkowitz, Nathaniel~R.
  Greenbaum, Matthew~P. Lungren, Chih-ying Deng, Roger~G. Mark, and Steven
  Horng. 2019{\natexlab{a}}.
\newblock \href {https://doi.org/10.1038/s41597-019-0322-0} {Mimic-cxr, a
  de-identified publicly available database of chest radiographs with free-text
  reports}.
\newblock \emph{Scientific Data}, 6(1).

\bibitem[{Johnson et~al.(2019{\natexlab{b}})Johnson, Pollard, Greenbaum,
  Lungren, ying Deng, Peng, Lu, Mark, Berkowitz, and
  Horng}]{johnson2019mimicjpg}
Alistair E.~W. Johnson, Tom~J. Pollard, Nathaniel~R. Greenbaum, Matthew~P.
  Lungren, Chih ying Deng, Yifan Peng, Zhiyong Lu, Roger~G. Mark, Seth~J.
  Berkowitz, and Steven Horng. 2019{\natexlab{b}}.
\newblock \href {https://arxiv.org/abs/1901.07042} {Mimic-cxr-jpg, a large
  publicly available database of labeled chest radiographs}.
\newblock \emph{Preprint}, arXiv:1901.07042.

\bibitem[{Khanna et~al.(2023)Khanna, Dejl, Yoon, Truong, Duong, Saenz, and
  Rajpurkar}]{khanna2023radgraph2}
Sameer~Tajdin Khanna, Adam Dejl, Kibo Yoon, Steven Q.~H. Truong, Hanh Duong,
  Agustina Saenz, and Pranav Rajpurkar. 2023.
\newblock \href {https://proceedings.mlr.press/v219/khanna23a.html} {Radgraph2:
  Modeling disease progression in radiology reports via hierarchical
  information extraction}.
\newblock In \emph{Machine Learning for Healthcare Conference}, pages 381--402.

\bibitem[{Koehn(2004)}]{koehn2004statistical}
Philipp Koehn. 2004.
\newblock \href {https://aclanthology.org/W04-3250/} {Statistical significance
  tests for machine translation evaluation}.
\newblock In \emph{Conference on Empirical Methods in Natural Language
  Processing}, pages 388--395.

\bibitem[{Lian et~al.(2021)Lian, Liu, Zhang, Gao, Liu, Zhang, and
  Yu}]{lian2021structure}
Jie Lian, Jingyu Liu, Shu Zhang, Kai Gao, Xiaoqing Liu, Dingwen Zhang, and
  Yizhou Yu. 2021.
\newblock \href {https://doi.org/10.1109/tmi.2021.3070847} {A structure-aware
  relation network for thoracic diseases detection and segmentation}.
\newblock \emph{IEEE Transactions on Medical Imaging}, 40(8):2042--2052.

\bibitem[{Lin(2004)}]{lin2004rouge}
Chin-Yew Lin. 2004.
\newblock \href {https://aclanthology.org/W04-1013/} {Rouge: A package for
  automatic evaluation of summaries}.
\newblock In \emph{Text Summarization Branches Out}, pages 74--81. Association
  for Computational Linguistics.

\bibitem[{Lin et~al.(2025)Lin, Holste, Wang, Zhou, Wei, Banerjee, Chen, Dai,
  Du, Dvornek, Ge, Guo, Hanaoka, Kim, Messina, Lu, Parra, Son, Soto, Urooj,
  Vidal, Yamagishi, Yan, Yang, Zhang, Zhou, Celi, Summers, Lu, Chen, Flanders,
  Shih, Wang, and Peng}]{lin2025cxr}
Mingquan Lin, Gregory Holste, Song Wang, Yiliang Zhou, Yishu Wei, Imon
  Banerjee, Pengyi Chen, Tianjie Dai, Yuexi Du, Nicha~C. Dvornek, Yuyan Ge,
  Zuwei Guo, Shouhei Hanaoka, Dongkyun Kim, Pablo Messina, Yang Lu, Denis
  Parra, Donghyun Son, \'{A}lvaro Soto, and 15 others. 2025.
\newblock \href {https://doi.org/10.1016/j.media.2025.103739} {Cxr-lt 2024: A
  miccai challenge on long-tailed, multi-label, and zero-shot disease
  classification from chest x-ray}.
\newblock \emph{Medical Image Analysis}, 106:103739.

\bibitem[{Liu et~al.(2026)Liu, Zhang, Qin, Gu, Jin, Preston, Xu, Kiblawi, Yim,
  Ossowski, Naumann, Wei, and Poon}]{liu2026unirg}
Qianchu Liu, Sheng Zhang, Guanghui Qin, Yu~Gu, Ying Jin, Sam Preston, Yanbo Xu,
  Sid Kiblawi, Wen-wai Yim, Timothy Ossowski, Tristan Naumann, Mu~Wei, and
  Hoifung Poon. 2026.
\newblock \href {https://doi.org/10.1038/s41467-026-78767-4} {Scaling medical
  imaging report generation with multimodal reinforcement learning}.
\newblock \emph{Nature Communications}.

\bibitem[{Moon et~al.(2026)Moon, Choi, Rabaey, Kim, Lee, Hong, Doe, Yoon, Kim,
  Sharma, Castro, Alvarez-Valle, and Choi}]{moon2026lunguage}
Jong~Hak Moon, Geon Choi, Paloma Rabaey, Min~Gwan Kim, Jung-Oh Lee, Hyuk~Gi
  Hong, Eun~Woo Doe, Hangyul Yoon, Jiyoun Kim, Harshita Sharma, Daniel~C
  Castro, Javier Alvarez-Valle, and Edward Choi. 2026.
\newblock \href {https://proceedings.mlr.press/v333/moon26a.html} {Lunguage: A
  benchmark for structured and sequential chest x-ray interpretation}.
\newblock In \emph{Conference on Health, Inference, and Learning}, volume 333
  of \emph{Proceedings of Machine Learning Research}, pages 148--197. PMLR.

\bibitem[{Oakden-Rayner et~al.(2020)Oakden-Rayner, Dunnmon, Carneiro, and
  Re}]{oakdenrayner2020hidden}
Luke Oakden-Rayner, Jared Dunnmon, Gustavo Carneiro, and Christopher Re. 2020.
\newblock \href {https://doi.org/10.1145/3368555.3384468} {Hidden
  stratification causes clinically meaningful failures in machine learning for
  medical imaging}.
\newblock In \emph{Proceedings of the ACM Conference on Health, Inference, and
  Learning}, pages 151--159. ACM.

\bibitem[{Ostmeier et~al.(2024)Ostmeier, Xu, Chen, Varma, Blankemeier,
  Bluethgen, Michalson, Moseley, Langlotz, Chaudhari, and
  Delbrouck}]{ostmeier2024green}
Sophie Ostmeier, Justin Xu, Zhihong Chen, Maya Varma, Louis Blankemeier,
  Christian Bluethgen, Arne~Edward Michalson, Michael Moseley, Curtis Langlotz,
  Akshay Chaudhari, and Jean-Benoit Delbrouck. 2024.
\newblock \href {https://doi.org/10.18653/v1/2024.findings-emnlp.21} {Green:
  Generative radiology report evaluation and error notation}.
\newblock In \emph{Findings of the Association for Computational Linguistics:
  EMNLP 2024}, pages 374--390. Association for Computational Linguistics.

\bibitem[{Papineni et~al.(2002)Papineni, Roukos, Ward, and
  Zhu}]{papineni2002bleu}
Kishore Papineni, Salim Roukos, Todd Ward, and Wei-Jing Zhu. 2002.
\newblock \href {https://doi.org/10.3115/1073083.1073135} {Bleu: a method for
  automatic evaluation of machine translation}.
\newblock In \emph{Association for Computational Linguistics}, pages 311--318.

\bibitem[{Peng et~al.(2018)Peng, Wang, Lu, Bagheri, Summers, and
  Lu}]{peng2018negbio}
Y.~Peng, X.~Wang, L.~Lu, M.~Bagheri, R.~Summers, and Z.~Lu. 2018.
\newblock Negbio: a high-performance tool for negation and uncertainty
  detection in radiology reports.
\newblock \emph{AMIA Joint Summits on Translational Science proceedings. AMIA
  Joint Summits on Translational Science}, 2017:188--196.

\bibitem[{Remy et~al.(2024)Remy, Demuynck, and Demeester}]{remy2024biolord}
Fran\c{c}ois Remy, Kris Demuynck, and Thomas Demeester. 2024.
\newblock \href {https://doi.org/10.1093/jamia/ocae029} {Biolord-2023: semantic
  textual representations fusing large language models and clinical knowledge
  graph insights}.
\newblock \emph{Journal of the American Medical Informatics Association},
  31(9):1844--1855.

\bibitem[{Sellergren et~al.(2026{\natexlab{a}})Sellergren, Gao, Mahvar,
  Kohlberger, Jamil, Traverse, Tono, Sadjad, Yang, Lau, Yatziv, Chen, Sterling,
  Philbrick, Tiwari, Liu, Jajoo, Sankarapu, Vispute, Purandare, Mishra,
  Schmidgall, Tu, Palepu, Park, Strother, Thapa, Cheng, Singh, Black, Matias,
  Chou, Hassidim, Goel, Barral, Warkentin, Shetty, Webster, Virmani, Steiner,
  Kirmizibayrak, and Golden}]{sellergren2026medgemma15}
Andrew Sellergren, Chufan Gao, Fereshteh Mahvar, Timo Kohlberger, Fayaz Jamil,
  Madeleine Traverse, Alberto Tono, Bashir Sadjad, Lin Yang, Charles Lau, Liron
  Yatziv, Tiffany Chen, Bram Sterling, Kenneth Philbrick, Richa Tiwari, Yun
  Liu, Madhuram Jajoo, Chandrashekar Sankarapu, Swapnil Vispute, and 23 others.
  2026{\natexlab{a}}.
\newblock \href {https://arxiv.org/abs/2604.05081} {Medgemma 1.5 technical
  report}.
\newblock \emph{Preprint}, arXiv:2604.05081.

\bibitem[{Sellergren et~al.(2026{\natexlab{b}})Sellergren, Kazemzadeh, Mahvar,
  Kiraly, Traverse, Kohlberger, Gao, Jaroensri, Xu, Jamil, Hughes, Lau, Chen,
  Yatziv, Chen, Sterling, Baby, Baby, Lai, Schmidgall, Yang, Chen, Bjornsson,
  Reddy, Brush, Philbrick, Sadjad, Asiedu, Mezerreg, Hu, Yang, Tiwari, Jansen,
  Singh, Kim, McDuff, Kozlowski, Sico, Kamath, Ferret, Pathak, Vieillard,
  Merhej, Perrin, Matejovicova, Ram\'{e}, Riviere, Rouillard, Mesnard, Cideron,
  Grill, Ramos, Yvinec, Casbon, Buchatskaya, Alayrac, Lepikhin, Feinberg,
  Borgeaud, Andreev, Hardin, Dadashi, Hussenot, Joulin, Bachem, Farabet,
  Barral, Warkentin, Shlens, Fleet, Azizi, Cotruta, Sanseviero, Martins, Kirk,
  Rao, Matias, Chou, Hassidim, Webster, Shetty, Goel, Liu, Kirmizibayrak,
  Steiner, Pilgrim, Golden, and Yang}]{sellergren2026medgemma}
Andrew Sellergren, Sahar Kazemzadeh, Fereshteh Mahvar, Atilla Kiraly, Madeleine
  Traverse, Timo Kohlberger, Chufan Gao, Ronnachai Jaroensri, Shawn Xu, Fayaz
  Jamil, C\'{i}an Hughes, Charles Lau, Justin Chen, Liron Yatziv, Tiffany Chen,
  Bram Sterling, Stefanie~Anna Baby, Susanna~Maria Baby, Jeremy Lai, and 69
  others. 2026{\natexlab{b}}.
\newblock \href {https://doi.org/10.1038/s41591-026-04626-w} {An open
  vision-language model for diverse medical applications}.
\newblock \emph{Nature Medicine}, 32(10):3695--3704.

\bibitem[{Shao et~al.(2026)Shao, Ling, Zhang, Wu, Wang, Gao, and
  Wang}]{shao2026trcgl}
Tong Shao, Hongshun Ling, Li~Zhang, Jinjing Wu, Junke Wang, Yuan Gao, and Fang
  Wang. 2026.
\newblock \href {https://arxiv.org/abs/2607.00975} {Trcgl-net: A long-tailed
  multi-label chest x-ray classification framework with generative data
  augmentation and label co-occurrence modeling}.
\newblock \emph{Preprint}, arXiv:2607.00975.

\bibitem[{Smit et~al.(2020)Smit, Jain, Rajpurkar, Pareek, Ng, and
  Lungren}]{smit2020combining}
Akshay Smit, Saahil Jain, Pranav Rajpurkar, Anuj Pareek, Andrew~Y. Ng, and
  Matthew Lungren. 2020.
\newblock \href {https://doi.org/10.18653/v1/2020.emnlp-main.117} {Combining
  automatic labelers and expert annotations for accurate radiology report
  labeling using bert}.
\newblock In \emph{Proceedings of the 2020 Conference on Empirical Methods in
  Natural Language Processing (EMNLP)}, pages 1500--1519. Association for
  Computational Linguistics.

\bibitem[{Vedantam et~al.(2015)Vedantam, Zitnick, and
  Parikh}]{vedantam2015cider}
Ramakrishna Vedantam, C.~Lawrence Zitnick, and Devi Parikh. 2015.
\newblock \href {https://doi.org/10.1109/cvpr.2015.7299087} {Cider:
  Consensus-based image description evaluation}.
\newblock In \emph{IEEE Conference on Computer Vision and Pattern Recognition},
  pages 4566--4575.

\bibitem[{Wang et~al.(2017)Wang, Peng, Lu, Lu, Bagheri, and
  Summers}]{wang2017chestxray8}
Xiaosong Wang, Yifan Peng, Le~Lu, Zhiyong Lu, Mohammadhadi Bagheri, and
  Ronald~M. Summers. 2017.
\newblock \href {https://doi.org/10.1109/cvpr.2017.369} {Chestx-ray8:
  Hospital-scale chest x-ray database and benchmarks on weakly-supervised
  classification and localization of common thorax diseases}.
\newblock In \emph{IEEE Conference on Computer Vision and Pattern Recognition},
  pages 3462--3471.

\bibitem[{Xu et~al.(2025)Xu, Zhang, Abderezaei, Bauml, Boodoo, Haghighi,
  Ganjizadeh, Brattain, Veen, Meng, Eyre, and Delbrouck}]{xu2025radeval}
Justin Xu, Xi~Zhang, Javid Abderezaei, Julie Bauml, Roger Boodoo, Fatemeh
  Haghighi, Ali Ganjizadeh, Eric Brattain, Dave~Van Veen, Zaiqiao Meng,
  David~W. Eyre, and Jean-Benoit Delbrouck. 2025.
\newblock \href {https://doi.org/10.18653/v1/2025.emnlp-demos.40} {Radeval: A
  framework for radiology text evaluation}.
\newblock In \emph{EMNLP (System Demonstrations)}, pages 546--557.

\bibitem[{Xu et~al.(2026)Xu, Chan, Li, Aljunied, Yuan, Wang, Xiao, Chen, Liu,
  Li, Sun, Shen, Wang, Hu, Pan, Tan, Xu, Zhao, Zhang, and Rong}]{xu2025lingshu}
Weiwen Xu, Hou~Pong Chan, Long Li, Mahani Aljunied, Ruifeng Yuan, Jianyu Wang,
  Chenghao Xiao, Guizhen Chen, Chaoqun Liu, Zhaodonghui Li, Yu~Sun, Junao Shen,
  Chaojun Wang, Can Hu, Siwei Pan, Jie Tan, Tingyang Xu, Deli Zhao, Hao Zhang,
  and Yu~Rong. 2026.
\newblock \href {https://doi.org/10.1109/tpami.2026.3730310} {Lingshu:
  Generalist foundation model for unified multimodal medical understanding and
  reasoning}.
\newblock \emph{IEEE Transactions on Pattern Analysis and Machine
  Intelligence}, 48(12):17751--17768.

\bibitem[{Yu et~al.(2023)Yu, Endo, Krishnan, Pan, Tsai, Reis, Fonseca, Lee,
  Abad, Ng, Langlotz, Venugopal, and Rajpurkar}]{yu2023evaluating}
Feiyang Yu, Mark Endo, Rayan Krishnan, Ian Pan, Andy Tsai, Eduardo~Pontes Reis,
  Eduardo Kaiser Ururahy~Nunes Fonseca, Henrique Min~Ho Lee, Zahra
  Shakeri~Hossein Abad, Andrew~Y. Ng, Curtis~P. Langlotz, Vasantha~Kumar
  Venugopal, and Pranav Rajpurkar. 2023.
\newblock \href {https://doi.org/10.1016/j.patter.2023.100802} {Evaluating
  progress in automatic chest x-ray radiology report generation}.
\newblock \emph{Patterns}, 4(9):100802.

\bibitem[{Zhang et~al.(2020)Zhang, Kishore, Wu, Weinberger, and
  Artzi}]{zhang2020bertscore}
Tianyi Zhang, Varsha Kishore, Felix Wu, Kilian~Q. Weinberger, and Yoav Artzi.
  2020.
\newblock \href {https://openreview.net/forum?id=SkeHuCVFDr} {Bertscore:
  Evaluating text generation with bert}.
\newblock In \emph{International Conference on Learning Representations}.

\bibitem[{Zhang et~al.(2026{\natexlab{a}})Zhang, Acosta, Miller, Huang, and
  Rajpurkar}]{zhang2025rexgradient}
Xiaoman Zhang, Julian~Nicolas Acosta, Joshua Miller, Ouwen Huang, and Pranav
  Rajpurkar. 2026{\natexlab{a}}.
\newblock \href {https://openreview.net/forum?id=guj0cWROvN}
  {Re{XG}radient-160k: A large-scale publicly available dataset of chest
  radiographs with free-text reports}.
\newblock In \emph{Machine Learning for Health 2025}.

\bibitem[{Zhang et~al.(2026{\natexlab{b}})Zhang, Wang, Gao, Liu, Varma, Xu,
  Ostmeier, Long, Gatidis, Dehkharghani, Michalson, Hong, Bluethgen, Guo,
  Ortiz, Altmayer, Bodapati, Janizek, Chang, Delbrouck, Chaudhari, and
  Langlotz}]{zhang2026chexone}
Yabin Zhang, Chong Wang, Yunhe Gao, Jiaming Liu, Maya Varma, Justin Xu, Sophie
  Ostmeier, Jin Long, Sergios Gatidis, Seena Dehkharghani, Arne Michalson,
  Eun~Kyoung Hong, Christian Bluethgen, Haiwei~Henry Guo, Alexander~Victor
  Ortiz, Stephan Altmayer, Sandhya Bodapati, Joseph~David Janizek, Ken Chang,
  and 3 others. 2026{\natexlab{b}}.
\newblock \href {https://arxiv.org/abs/2604.00493} {A reasoning-enabled
  vision-language foundation model for chest x-ray interpretation}.
\newblock \emph{Preprint}, arXiv:2604.00493.

\bibitem[{Zhao et~al.(2024)Zhao, Wu, Zhang, Zhang, Wang, and
  Xie}]{zhao2024ratescore}
Weike Zhao, Chaoyi Wu, Xiaoman Zhang, Ya~Zhang, Yanfeng Wang, and Weidi Xie.
  2024.
\newblock \href {https://doi.org/10.18653/v1/2024.emnlp-main.836} {Ratescore: A
  metric for radiology report generation}.
\newblock In \emph{Proceedings of the 2024 Conference on Empirical Methods in
  Natural Language Processing}, pages 15004--15019. Association for
  Computational Linguistics.

\end{thebibliography}

\clearpage

\appendix
\numberwithin{table}{section}
\renewcommand{\thetable}{\Alph{section}\arabic{table}}
\renewcommand{\topfraction}{0.88}
\renewcommand{\dbltopfraction}{0.88}
\renewcommand{\textfraction}{0.08}
\renewcommand{\floatpagefraction}{0.75}
\makeatletter
\setlength{\@fptop}{0pt}
\setlength{\@fpsep}{12pt}
\setlength{\@fpbot}{0pt plus 1fil}
\setlength{\@dblfptop}{0pt}
\setlength{\@dblfpsep}{14pt}
\setlength{\@dblfpbot}{0pt plus 1fil}
\makeatother
\section{Finding Co-Occurrence Graph}
\label{app:graph}

\begin{table*}[t]
\centering\footnotesize\setlength{\tabcolsep}{1.6pt}
\begin{tabular}{@{}lrrrrrrrrrrrrrr@{}}
\toprule
 & & & \multicolumn{2}{c}{\shortstack{MedGemma\\1.5}} & \multicolumn{2}{c}{\shortstack{Lingshu-\\7B}} & \multicolumn{2}{c}{MAIRA-2} & \multicolumn{2}{c}{\shortstack{CheX-\\agent-2}} & \multicolumn{2}{c}{CheXOne} & \multicolumn{2}{c}{\shortstack{UniRG-\\CXR}} \\
\cmidrule(lr){4-5}\cmidrule(lr){6-7}\cmidrule(lr){8-9}\cmidrule(lr){10-11}\cmidrule(lr){12-13}\cmidrule(l){14-15}
Directed edge & NPMI & Studies & w/o & w/ & w/o & w/ & w/o & w/ & w/o & w/ & w/o & w/ & w/o & w/ \\
\midrule
Pneumothorax $\to$ Subcut. Emph. & 0.421 & 814 & 0.9 & 4.4 & 0.4 & 0.0 & 0.5 & 6.7 & 0.5 & 4.4 & 0.6 & 4.4 & 0.5 & 4.4 \\
Pneumothorax $\to$ Pneumomed. & 0.263 & 175 & 0.0 & 2.0 & 0.1 & 0.0 & 0.2 & 2.0 & 0.0 & 0.0 & 0.0 & 0.0 & 0.3 & 2.0 \\
Lung Opacity $\to$ Nodule & 0.162 & 2,457 & 1.6 & 1.7 & 0.0 & 0.2 & 0.4 & 2.1 & 0.5 & 0.4 & 0.6 & 0.8 & 0.6 & 1.0 \\
Support Devices $\to$ Subcut. Emph. & 0.132 & 1,103 & 0.8 & 1.2 & 0.2 & 0.4 & 0.1 & 1.1 & 0.7 & 0.5 & 0.7 & 0.7 & 0.6 & 0.6 \\
Pneumothorax $\to$ Pneumoperit. & 0.126 & 61 & 0.5 & 0.0 & 0.0 & 0.0 & 0.1 & 0.0 & 0.1 & 0.0 & 0.1 & 0.0 & 0.2 & 0.0 \\
Pneumothorax $\to$ Fracture & 0.123 & 788 & 1.5 & 2.0 & 0.9 & 0.0 & 0.6 & 6.0 & 2.6 & 0.0 & 0.2 & 0.0 & 1.7 & 2.0 \\
Cardiomegaly $\to$ Tortuous Aorta & 0.120 & 996 & 0.2 & 0.2 & 2.9 & 3.2 & 10.5 & 12.3 & 1.6 & 0.6 & 2.5 & 3.5 & 4.1 & 6.9 \\
\bottomrule
\end{tabular}
\caption{Directed edges, smoothed normalized pointwise mutual information (NPMI), joint training studies, and rare-finding false-positive rates (\%) on MIMIC-CXR without (w/o) and with (w/) the companion. Emph.\ is emphysema, Pneumomed.\ is pneumomediastinum, Pneumoperit.\ is pneumoperitoneum, and Subcut.\ is subcutaneous.}
\label{tab:app_vlm_edges}
\end{table*}

\begin{table}[t]
\centering\footnotesize\setlength{\tabcolsep}{1.8pt}
\begin{tabular}{@{}lrrrr@{}}
\toprule
 & \multicolumn{2}{c}{All} & \multicolumn{2}{c}{Sep.\ sentences} \\
\cmidrule(lr){2-3}\cmidrule(l){4-5}
Edge & $n$ & Rate & $n$ & Rate \\
\midrule
Pneumothorax--Subcut. Emph. & 457 & 0.98 & 406 & 0.98 \\
Lung Opacity--Pneumonia & 2,227 & 0.93 & 735 & 0.85 \\
Lung Lesion--Mass & 55 & 0.91 & 31 & 0.87 \\
Fracture--Pneumothorax & 268 & 0.91 & 249 & 0.90 \\
Consolidation--Pneumonia & 803 & 0.90 & 417 & 0.85 \\
Fracture--Subcut. Emph. & 87 & 0.89 & 76 & 0.87 \\
Mass--Pleural Thick. & 22 & 0.86 & 13 & -- \\
Fibrosis--Lung Opacity & 43 & 0.86 & 23 & 0.78 \\
Lung Lesion--Nodule & 45 & 0.84 & 15 & -- \\
Lung Opacity--Nodule & 474 & 0.76 & 349 & 0.70 \\
Pleural Eff.--Pneumothorax & 1,318 & 0.76 & 993 & 0.69 \\
Consolidation--Pleural Eff. & 1,399 & 0.76 & 994 & 0.69 \\
Pleural Eff.--Subcut. Emph. & 310 & 0.75 & 294 & 0.75 \\
Lung Opacity--Mass & 385 & 0.74 & 268 & 0.66 \\
Atelectasis--Pleural Eff. & 4,581 & 0.72 & 2,842 & 0.60 \\
Lung Opacity--Pleural Eff. & 4,438 & 0.70 & 3,174 & 0.61 \\
Atelectasis--Lung Opacity & 4,937 & 0.70 & 2,395 & 0.43 \\
Consolidation--Mass & 96 & 0.70 & 71 & 0.61 \\
Fracture--Pleural Thick. & 45 & 0.69 & 30 & 0.53 \\
Atelectasis--Pneumothorax & 972 & 0.64 & 880 & 0.61 \\
Lung Lesion--Pleural Eff. & 95 & 0.60 & 89 & 0.58 \\
Nodule--Pleural Thick. & 25 & 0.60 & 21 & 0.57 \\
Atelectasis--Subcut. Emph. & 242 & 0.59 & 236 & 0.59 \\
Consolidation--Lung Opacity & 1,194 & 0.58 & 879 & 0.53 \\
Consolidation--Lung Lesion & 27 & 0.56 & 22 & 0.55 \\
Mass--Nodule & 66 & 0.50 & 46 & 0.48 \\
Emphysema--Lung Opacity & 22 & 0.41 & 20 & 0.40 \\
\bottomrule
\end{tabular}
\caption{Same-side rate $\rho_{ij}$ over all $n$ studies naming one side per finding and over separate (Sep.) sentences (chance 0.46 to 0.56, dash for $n<20$). Eff.\ is effusion, Emph.\ is emphysema, Subcut.\ is subcutaneous, and Thick.\ is thickening.}
\label{tab:app_sides}
\end{table}

\paragraph{Edges.}
Table~\ref{tab:app_vlm_edges} lists the seven directed edges and each model's false-positive rates on MIMIC-CXR without and with the companion (up to 12.3\% on Cardiomegaly to Tortuous Aorta).
In pooled RadCoG-Assoc, CheXagent-2's jump from 0.5\% to 4.4\% on Pneumothorax to Subcutaneous Emphysema is offset by lower companion-present rates on higher-prevalence edges to give 1.000.
Graph weights come from the training labels, whereas RadCoG reads report text.
The two differ most on Enlarged Cardiomediastinum, which the extractor affirms in \paperValue{
}{2,358} of \paperValue{
}{16,856} labeled training reports.
This extracted-label filter removes \paperValue{
}{12} of \paperValue{
}{86} positive edges (leaving 74) and three of ten directed edges (leaving seven).
With all unpruned edges, RadCoG-Assoc is \paperValue{
}{0.113} instead of \paperValue{
}{0.069} for associative additions and \paperValue{
}{0.978} instead of \paperValue{
}{1.000} for random additions.
Across pairs with at least five joint studies, the weights correlate with those of two external hospitals at $r=\paperValue{
}{0.691}$ across \paperValue{
}{191,059} CheXpert Plus studies \citep{chambon2024chexpertplus} and $r=\paperValue{
}{0.544}$ across \paperValue{
}{4,555} PadChest-GR studies \citep{decastro2025padchestgr,bustos2020padchest}.

\paragraph{Sides of linked findings.}
Table~\ref{tab:app_sides} lists $\rho_{ij}$ for each positive edge with at least 20 side-labeled training reports, using the side rules of Appendix~\ref{app:extractor}.
Because one modifier such as \textit{left} can govern two findings in a single sentence, the separate-sentences columns keep only reports where different sentences state the two sides.
Across separate sentences, $\rho_{ij}$ is lower for most edges and drops to \paperValue{
}{43}\% for Atelectasis and Lung Opacity because separate sentences often describe separate regions.
Among the 25 edges with at least 20 separate-sentence studies, three fall below 0.50 (0.40 to 0.48).
The rate is highest for Pneumothorax and Subcutaneous Emphysema, at \paperValue{
}{98}\% under both definitions.

\paragraph{Overlap with the test cohorts.}
All \paperValue{
}{3,511} CXR-LT 2024 studies outside the official MIMIC-CXR training split (including \paperValue{
}{1,476} test studies) were excluded from the graph.
On ReXGradient, \paperValue{
}{1,699} test references share verbatim text with a report used during rule development.
When those overlapping references are excluded, the five models with the lowest RadCoG-Assoc score \paperValue{
}{0.391} to \paperValue{
}{0.554}, and each 95\% interval stays below one.

\section{Finding Extractor}
\label{app:extractor}

\paragraph{Mentions and Normal.}
The extractor reads Findings, Impression, and unlabeled clinical paragraphs, and splits clauses at words such as \textit{without} and \textit{however} or at a comma before a negation.
Exclusion cues are searched up to 75 characters before and 60 after a mention.
Finding scope follows CXR-LT 2024 conventions, under which vascular congestion alone does not count as Edema, and unlisted abnormalities such as scoliosis preclude Normal unless an explicit normal-chest clause overrides an unhedged finding.

\paragraph{Location, severity, and comparison.}
Attribute words are read between a mention and neighboring mentions in the same clause, stopping at a comma, a conjunction, or a linking word such as \textit{suggesting}.
\textit{Bilateral} assigns both sides, \textit{small} and \textit{trace} map to mild, \textit{large} maps to severe, and \textit{new} maps to worse.
Under RadGraph2 and ReXVal conventions, Edema, Pneumoperitoneum, Hernia, and cardiac or mediastinal findings take no side or zone, and a support device takes the location of its tip.

\begin{table}[t]
\centering\footnotesize\setlength{\tabcolsep}{2.3pt}
\begin{tabular}{@{}lcccccc@{}}
\toprule
 & \multicolumn{3}{c}{RadGraph2} & \multicolumn{3}{c}{LUNGUAGE} \\
\cmidrule(lr){2-4}\cmidrule(l){5-7}
Attribute & Prec. & Rec. & Wrong\,$\downarrow$ & Prec. & Rec. & Wrong\,$\downarrow$ \\
\midrule
Side & 0.861 & 0.973 & 0.0 & 0.960 & 0.823 & 0.3 \\
Zone & 0.806 & 0.919 & 0.0 & 0.957 & 0.767 & 0.5 \\
Severity & 0.910 & 0.942 & 0.0 & 0.941 & 0.900 & 0.3 \\
Comparison & 0.841 & 0.734 & 0.0 & 0.904 & 0.733 & 1.6 \\
\bottomrule
\end{tabular}
\caption{Attribute extraction against human annotations on RadGraph2 and LUNGUAGE. Prec.\ is precision, Rec.\ is recall, and Wrong is the percentage of shared findings where both state a value with no overlap.}
\label{tab:app_attributes}
\end{table}

\begin{table*}[t]
\centering\footnotesize\setlength{\tabcolsep}{4pt}
\begin{tabular}{@{}lrccc@{\hskip 14pt}lrccc@{}}
\toprule
Finding & Studies & Prec. & Rec. & F1 & Finding & Studies & Prec. & Rec. & F1 \\
\midrule
Atelectasis & 125 & 0.571 & 0.936 & 0.709 & Mass & 20 & 0.680 & 0.850 & 0.756 \\
Calcification of the Aorta & 47 & 0.955 & 0.894 & 0.923 & Nodule & 33 & 0.865 & 0.970 & 0.914 \\
Cardiomegaly & 159 & 0.900 & 0.792 & 0.843 & Normal & 37 & 0.939 & 0.838 & 0.886 \\
Consolidation & 74 & 0.842 & 0.932 & 0.885 & Pleural Effusion & 183 & 0.795 & 0.973 & 0.875 \\
Edema & 101 & 0.716 & 0.673 & 0.694 & Pleural Other & 19 & 0.577 & 0.789 & 0.667 \\
Emphysema & 29 & 0.600 & 0.828 & 0.696 & Pleural Thickening & 22 & 1.000 & 0.955 & 0.977 \\
Enlarged Cardiomediastinum & 118 & 1.000 & 0.119 & 0.212 & Pneumomediastinum & 35 & 0.909 & 0.857 & 0.882 \\
Fibrosis & 22 & 0.895 & 0.773 & 0.829 & Pneumonia & 22 & 0.163 & 0.591 & 0.255 \\
Fracture & 48 & 0.956 & 0.896 & 0.925 & Pneumoperitoneum & 24 & 0.857 & 1.000 & 0.923 \\
Hernia & 19 & 0.850 & 0.895 & 0.872 & Pneumothorax & 49 & 0.825 & 0.959 & 0.887 \\
Infiltration & 12 & 0.500 & 0.583 & 0.538 & Subcutaneous Emphysema & 42 & 0.875 & 1.000 & 0.933 \\
Lung Lesion & 6 & 0.250 & 0.333 & 0.286 & Support Devices & 221 & 0.906 & 0.959 & 0.932 \\
Lung Opacity & 199 & 0.898 & 0.975 & 0.935 & Tortuous Aorta & 33 & 0.800 & 0.970 & 0.877 \\
\bottomrule
\end{tabular}
\caption{Per-label extraction performance on the clinician-labeled MIMIC-CXR test studies of CXR-LT 2024. Studies is the number of studies with the label, Prec.\ is precision, and Rec.\ is recall.}
\label{tab:app_extractor}
\end{table*}

Table~\ref{tab:app_attributes} evaluates the attribute rules on the \paperValue{
}{150} test reports of RadGraph2 and on \paperValue{
}{1,472} reports of LUNGUAGE \citep{moon2026lunguage}.
Disjoint wrong values occur on 0.0\% of shared findings on RadGraph2 and at most \paperValue{
}{1.6}\% on LUNGUAGE, excluding attribute omissions (up to \paperValue{
}{26.7}\%), false attribute calls (up to \paperValue{
}{19.4}\%), and unilateral-versus-bilateral overlaps.
On the \paperValue{
}{68} test sentence pairs of RaTE-Eval \citep{zhao2024ratescore} that mention a graph finding, extracted false-finding counts correlate with radiologists ($\tau=\paperValue{
}{0.316}$, 95\% interval [\paperValue{
}{0.117}, \paperValue{
}{0.490}]).
Location-error counts do not correlate ($\tau={}$\paperValue{
}{$-$0.012} [\paperValue{
}{$-$0.073}, \paperValue{
}{0.041}]), because thoracic side and zone rules match \paperValue{
}{1} of roughly \paperValue{
}{28} location errors across multi-organ sentences.\looseness=-1

\paragraph{Rule sources and tests.}
The finding patterns cover \textit{opacifications}, pulmonary scarring, and abnormal interstitial markings for Lung Opacity, \textit{volume loss} for Atelectasis, and blunted costophrenic angles for Pleural Effusion.
Phrases that CXR-LT training labels seldom count, such as \textit{chronic interstitial changes}, are left unmatched.
The patterns match \paperValue{
}{98.4}\% of \paperValue{
}{638} synthetic test sentences written by assistant language models (Claude Code and OpenAI Codex) without access to the rules, and assistant readers agreed with \paperValue{
}{99.5}\% of \paperValue{
}{600} extracted ReXGradient mentions.
On unseen MIMIC-CXR training reports, the patterns reach \paperValue{
}{0.731} Macro-F1 against training labels.
By comparison, \texttt{Angelakeke/RaTE-NER-Deberta} \citep{zhao2024ratescore,he2023debertav3} paired with \texttt{FremyCompany/BioLORD-2023-C} \citep{remy2024biolord} reaches \paperValue{
}{0.548}, and their union reaches \paperValue{
}{0.727}.
The pretrained pipeline loses precision (\paperValue{
}{0.597} versus \paperValue{
}{0.807}) because dense similarity merges related findings, and \paperValue{
}{71}\% of its false positives name another finding (most often atelectasis mapped to pneumothorax).
This comparison favors the rules, which were authored on reports from the same hospital whereas both neural checkpoints were used off the shelf.\looseness=-1

\paragraph{Accuracy.}
On the 406 clinician-labeled MIMIC-CXR test studies, Macro-F1 is \paperValue{
}{0.773}, with \paperValue{
}{0.723} over common findings and \paperValue{
}{0.800} over rare findings (Table~\ref{tab:app_extractor}).
Fifteen normal studies share verbatim text with rule-development reports, and excluding them leaves Macro-F1 at \paperValue{
}{0.770}.
F1 is lowest on Enlarged Cardiomediastinum and Pneumonia for opposite reasons.
Enlarged Cardiomediastinum has 1.000 precision but 0.119 recall because reports state cardiomediastinal widening indirectly through cardiac or vascular phrasing, whereas Pneumonia has 0.591 recall but 0.163 precision because the extractor affirms \textit{possible pneumonia} differentials that clinicians leave unlabeled.
When external clinician binary labels serve as $\mathbf{y}_n$ and extracted human-report labels serve as $\hat{\mathbf{y}}_n$ (without reference attributes), human reports score \paperValue{
}{0.838} on RadCoG-Rec and \paperValue{
}{0.305} on RadCoG-Assoc (95\% interval [\paperValue{
}{0.14}, \paperValue{
}{0.75}] over \paperValue{
}{28} false rare additions).
On \paperValue{
}{500} English PadChest-GR reports, the same cross-source comparison gives \paperValue{
}{0.355} on RadCoG-Rec.
These cross-source scores reflect uncoupled mismatch between external chart-labeling rules and hedged report wording, and therefore do not bound coupled report-to-report evaluation where the same extractor reads both reference and generated texts.\looseness=-1

\FloatBarrier
\section{Evaluation Details}
\label{app:models}

\begin{table*}[t]
\centering\footnotesize\setlength{\tabcolsep}{1.5pt}
\begin{tabular}{@{}lcccccccc@{}}
\toprule
 & \multicolumn{4}{c}{MIMIC-CXR} & \multicolumn{4}{c}{ReXGradient} \\
\cmidrule(lr){2-5}\cmidrule(l){6-9}
Model & Rec\,$\uparrow$ & Presence\,$\uparrow$ & Assoc\,$\uparrow$ & Matched Assoc & Rec\,$\uparrow$ & Presence\,$\uparrow$ & Assoc\,$\uparrow$ & Matched Assoc \\
\midrule
MedGemma 1.5 & [0.15, 0.26] & \underline{0.227} & [0.40, 1.00] & 0.338 [0.19, 0.63] & [0.13, 0.15] & 0.149 & [0.41, 1.00] & \underline{0.612} [0.39, 1.02] \\
Lingshu-7B & [0.02, 0.03] & 0.040 & [0.55, 1.00] & \textbf{0.813} [0.50, 1.31] & [0.04, 0.05] & 0.045 & [0.27, 0.69] & \textbf{0.623} [0.35, 1.12] \\
\arrayrulecolor{black!35}\midrule[0.25pt]\arrayrulecolor{black}
MAIRA-2 & [0.12, 0.19] & 0.221 & [0.40, 0.76] & 0.421 [0.28, 0.61] & [0.07, 0.11] & 0.093 & [0.25, 0.42] & 0.357 [0.26, 0.48] \\
CheXagent-2 & [0.12, 0.19] & 0.190 & [0.60, 1.00] & \underline{0.758} [0.42, 1.80] & [0.13, 0.22] & \underline{0.182} & [0.31, 0.75] & 0.555 [0.35, 0.96] \\
CheXOne$^\dagger$ & [0.13, 0.20] & 0.205 & [0.36, 1.00] & 0.360 [0.20, 0.68] & [0.12, 0.18] & 0.157 & [0.27, 0.48] & 0.450 [0.32, 0.62] \\
UniRG-CXR$^\dagger$ & [0.17, 0.29] & \textbf{0.248} & [0.35, 0.81] & 0.377 [0.25, 0.60] & [0.15, 0.24] & \textbf{0.198} & [0.31, 0.59] & 0.545 [0.38, 0.79] \\
\bottomrule
\end{tabular}
\caption{95\% bootstrap intervals and variants with one frontal image (thin rule separates general and chest X-ray models). Rec is RadCoG-Rec, Assoc is RadCoG-Assoc, Presence omits attributes, and unclipped Matched Assoc matches counts (1.000 is parity). $^\dagger$ marks models trained on ReXGradient. Best in bold, second best underlined, per column.}
\label{tab:app_vlm_ci}
\end{table*}

\begin{table*}[t]
\centering\small\setlength{\tabcolsep}{5.2pt}
\begin{tabular}{@{}lcccc@{}}
\toprule
Metric & RadEvalX & ReXVal & RadEvalExpert & RadPref \\
\midrule
\multicolumn{5}{@{}l}{\textit{All references}} \\
RaTEScore & [0.03, 0.31] & [0.37, 0.62] & [$-$0.01, 0.13] & [0.36, 0.52] \\
RadCliQ-v1 & [0.13, 0.42] & [0.55, 0.69] & [0.06, 0.20] & [0.39, 0.55] \\
Label diff. & [0.42, 0.69] & [0.44, 0.64] & [0.37, 0.50] & [0.43, 0.60] \\
26-label F1 & [0.36, 0.64] & [0.28, 0.55] & [0.00, 0.18] & [0.50, 0.66] \\
Extractor error count & [0.50, 0.72] & [0.64, 0.80] & [0.47, 0.59] & [0.38, 0.54] \\
Missed pairs (partial) & [$-$0.17, 0.21] & [$-$0.06, 0.26] & [$-$0.09, 0.12] & [$-$0.27, $-$0.03] \\
Companion rare (partial) & -- & -- & [$-$0.08, 0.10] & [$-$0.07, 0.10] \\
\midrule
\multicolumn{5}{@{}l}{\textit{Abnormal references}} \\
RaTEScore & [$-$0.06, 0.31] & [0.21, 0.50] & [$-$0.04, 0.11] & [0.45, 0.59] \\
RadCliQ-v1 & [$-$0.02, 0.41] & [0.39, 0.62] & [0.02, 0.17] & [0.47, 0.63] \\
Label diff. & [0.24, 0.62] & [0.29, 0.54] & [0.20, 0.37] & [0.35, 0.59] \\
26-label F1 & [$-$0.32, 0.34] & [0.04, 0.39] & [$-$0.21, $-$0.06] & [0.45, 0.65] \\
Extractor error count & [0.25, 0.60] & [0.55, 0.75] & [0.34, 0.49] & [0.32, 0.51] \\
Missed pairs (partial) & [$-$0.18, 0.37] & [$-$0.04, 0.33] & [$-$0.08, 0.15] & [$-$0.26, 0.05] \\
Companion rare (partial) & -- & -- & [$-$0.12, 0.07] & [$-$0.02, 0.18] \\
\midrule
\multicolumn{5}{@{}l}{\textit{Candidates of the same reference (\%)}} \\
RaTEScore & -- & 61.2 & 56.5 & \textbf{82.6} \\
RadCliQ-v1 & -- & \underline{66.3} & 57.5 & 80.2 \\
Label diff. & -- & 57.8 & \underline{66.4} & 78.5 \\
26-label F1 & -- & 52.0 & 52.6 & \underline{81.4} \\
Extractor error count & -- & \textbf{72.9} & \textbf{68.8} & 79.1 \\
\bottomrule
\end{tabular}
\caption{95\% bootstrap intervals from 1,000 reference resamples for Kendall $\tau$ and partial Spearman correlations controlling for extractor error count, plus ranked same-reference pair agreement (\%). Label diff.\ is Label differences. Best in bold, second best underlined, per column.}
\label{tab:app_ci}
\end{table*}

\begin{table*}[t]
\centering\footnotesize\setlength{\tabcolsep}{5pt}
\begin{tabular}{@{}lccccc@{}}
\toprule
 & \multicolumn{3}{c}{Missed pairs (\%)} & \multicolumn{2}{c}{False rare findings (\%)} \\
\cmidrule(lr){2-4}\cmidrule(l){5-6}
Model & Common--common\,$\downarrow$ & Common--rare\,$\downarrow$ & Rare--rare\,$\downarrow$ & Without\,$\downarrow$ & With\,$\downarrow$ \\
\midrule
\multicolumn{6}{@{}l}{\textit{MIMIC-CXR}} \\
MedGemma 1.5 & \underline{63.2} & \textbf{75.5} & \textbf{97.2} & 0.9 & 1.4 \\
Lingshu-7B & 92.8 & 98.6 & 100.0 & \textbf{0.7} & \underline{0.9} \\
\arrayrulecolor{black!35}\midrule[0.25pt]\arrayrulecolor{black}
MAIRA-2 & 72.5 & 83.1 & \underline{97.4} & 2.5 & 4.4 \\
CheXagent-2 & 69.1 & 86.4 & 99.1 & \underline{0.8} & \textbf{0.7} \\
CheXOne$^\dagger$ & 69.9 & 77.3 & 100.0 & 1.0 & 1.6 \\
UniRG-CXR$^\dagger$ & \textbf{62.9} & \underline{77.2} & 98.1 & 1.3 & 2.5 \\
\midrule
\multicolumn{6}{@{}l}{\textit{ReXGradient}} \\
MedGemma 1.5 & \underline{61.9} & 95.7 & 100.0 & \underline{0.5} & \underline{0.9} \\
Lingshu-7B & 88.8 & 99.6 & 99.6 & \textbf{0.2} & \textbf{0.5} \\
\arrayrulecolor{black!35}\midrule[0.25pt]\arrayrulecolor{black}
MAIRA-2 & 82.1 & 93.3 & 99.8 & 1.0 & 3.1 \\
CheXagent-2 & 68.2 & 91.3 & \textbf{88.3} & \underline{0.5} & 1.2 \\
CheXOne$^\dagger$ & 70.0 & \textbf{88.1} & 99.9 & 0.6 & 1.8 \\
UniRG-CXR$^\dagger$ & \textbf{58.6} & \underline{91.0} & \underline{93.2} & 0.7 & 1.6 \\
\bottomrule
\end{tabular}
\caption{Failure rates (\%) with one frontal image (thin rule separates general and chest X-ray models). Missed pairs omit a finding or its attributes, and false rare findings are without or with the companion. $^\dagger$ marks models trained on ReXGradient. Best in bold, second best underlined, per column.}
\label{tab:app_failures}
\end{table*}

\paragraph{Prompts, decoding, and compute.}
The six evaluated models span 3.1B (CheXagent-2), 4.1B (CheXOne), 4.3B (MedGemma 1.5), 6.9B (MAIRA-2), 8.3B (Lingshu-7B), and 8.8B (UniRG-CXR) parameters.
MAIRA-2 uses its released image processor and built-in prompt template.
CheXagent-2 uses \textit{Write a structured findings section for the CXR.}, CheXOne uses \textit{Write an example findings section for the CXR.}, and MedGemma 1.5 uses \textit{findings:}.
UniRG-CXR and Lingshu-7B use the official Findings-and-Impression prompts from their model card and evaluation script, and generated text from the Impression header onward is stripped before scoring.
CheXOne and Lingshu-7B keep their released 1.05 repetition penalty.
The frontal input is the first posteroanterior view or, when absent, the first anteroposterior view, with 16-bit ReXGradient images linearly scaled to 8 bits.
An output is counted as malformed when it has fewer than three words of findings, repeats a sentence four or more times, or hits the 512-token limit.
Malformed outputs occur in \paperValue{
}{7.5}\% of MedGemma 1.5 generations on MIMIC-CXR and at most \paperValue{
}{3.3}\% elsewhere.
Model inference took about 31 GPU hours before rounding on shared 183 GB NVIDIA B200 GPUs (about 11 hours for single-view inputs, 15 for richer inputs, and 6 for validation checks).
RadCoG runs on CPU and scores 2,020 reports in about 14 seconds on one Intel Xeon Silver 4310 thread.

\paragraph{RadCoG-Assoc.}
On the development split, Matched Assoc scores \paperValue{
}{0.105} under simulated associative additions.
Tables~\ref{tab:app_vlm_ci} and~\ref{tab:app_failures} report single-view RadCoG variants, 95\% bootstrap intervals from 1,000 patient resamples, and stratum-level clinical failure rates.
On ReXGradient, dropping any single directed edge still leaves the five models with the lowest RadCoG-Assoc adding rare findings at least \paperValue{
}{1.7} times as often with the companion.

\paragraph{Flags and error types.}
ReXVal provides four candidates per reference across 50 references with six-radiologist mean error counts, and RadEvalExpert provides three candidates per reference across 208 references with single-radiologist counts.
Across both sets, \paperValue{
}{351} candidates trigger the missed-pair flag across \paperValue{
}{39} informative references and \paperValue{
}{73} trigger the 15-label false-rare flag across \paperValue{
}{56} informative references.
From 2,000 reference bootstrap resamples, 95\% intervals of the within-reference ratios are [\paperValue{
}{1.13}, \paperValue{
}{1.73}] for missed findings under the missed-pair flag and [\paperValue{
}{1.66}, \paperValue{
}{3.21}] for false findings under the false-rare flag, while both cross-type intervals include one.
Separating error subtypes shows that omissions are \paperValue{
}{1.6} [\paperValue{
}{1.28}, \paperValue{
}{2.07}] times as frequent when a pair lacks a finding.
Location or severity errors are \paperValue{
}{1.6} [\paperValue{
}{1.14}, \paperValue{
}{2.29}] times as frequent when a shared finding has a location or severity disagreement, and \paperValue{
}{1.5} [\paperValue{
}{1.06}, \paperValue{
}{2.33}] times as frequent under a false-rare flag.
RadEvalX provides one candidate per reference across 100 references, and RadPref provides two candidates per reference across 100 references without category counts.\looseness=-1

\paragraph{Agreement with radiologists.}
BERTScore, CheXbert similarity, RadGraph F1, RaTEScore, and RadCliQ-v1 come from RadEval \citep{xu2025radeval}, and empty error-type entries in two RadEvalExpert annotations count as zero.
Table~\ref{tab:app_ci} reports 95\% bootstrap intervals from 1,000 reference resamples \citep{koehn2004statistical} and same-reference candidate-pair agreement.
Across these benchmarks, \paperValue{
}{45} of \paperValue{
}{96} distinct reference texts in RadEvalX, \paperValue{
}{1} of \paperValue{
}{49} in ReXVal, \paperValue{
}{10} of \paperValue{
}{208} in RadEvalExpert, and \paperValue{
}{13} of \paperValue{
}{98} in RadPref match a report used during rule development.
When overlapping references are excluded, $\tau$ of $E_n$ is \paperValue{
}{0.609}, \paperValue{
}{0.731}, \paperValue{
}{0.528}, and \paperValue{
}{0.476}, remaining highest on all three error-count sets.

\begin{table*}[t]
\centering\footnotesize\setlength{\tabcolsep}{2.4pt}
\begin{tabular}{@{}lcccccccccccc@{}}
\toprule
 & \multicolumn{6}{c}{MIMIC-CXR} & \multicolumn{6}{c}{ReXGradient} \\
\cmidrule(lr){2-7}\cmidrule(l){8-13}
Model & ROUGE-L & RadG. & CliQ\,$\downarrow$ & F1 & Rec\,$\uparrow$ & Assoc\,$\uparrow$ & ROUGE-L & RadG. & CliQ\,$\downarrow$ & F1 & Rec\,$\uparrow$ & Assoc\,$\uparrow$ \\
\midrule
MedGemma 1.5 & 0.216 & 0.186 & 1.571 & 0.240 & 0.182 & 0.672 & 0.281 & \underline{0.251} & 1.179 & 0.234 & 0.129 & \underline{0.509} \\
Lingshu-7B & 0.221 & 0.152 & 1.601 & 0.143 & 0.037 & \underline{0.915} & 0.242 & 0.171 & 1.358 & 0.148 & 0.043 & 0.300 \\
\arrayrulecolor{black!35}\midrule[0.25pt]\arrayrulecolor{black}
MAIRA-2 & \underline{0.331} & \underline{0.262} & \underline{1.139} & 0.283 & 0.105 & 0.503 & 0.256 & 0.198 & 1.218 & 0.268 & 0.108 & 0.422 \\
CheXagent-2 & 0.279 & 0.246 & 1.234 & \textbf{0.342} & 0.137 & \textbf{1.000} & 0.254 & 0.203 & 1.229 & \underline{0.342} & \underline{0.212} & \textbf{0.513} \\
CheXOne$^\dagger$ & 0.262 & 0.247 & 1.195 & 0.263 & \underline{0.183} & 0.743 & \underline{0.285} & 0.235 & \underline{1.069} & 0.262 & 0.142 & 0.332 \\
UniRG-CXR$^\dagger$ & \textbf{0.347} & \textbf{0.306} & \textbf{0.946} & \underline{0.337} & \textbf{0.190} & 0.776 & \textbf{0.343} & \textbf{0.289} & \textbf{0.890} & \textbf{0.376} & \textbf{0.252} & 0.392 \\
\bottomrule
\end{tabular}
\caption{Scores with release-supported inputs (thin rule separates general and chest X-ray models). RadG.\ is RadGraph F1, CliQ is RadCliQ-v1, F1 is Macro-F1, Rec is RadCoG-Rec, Assoc is RadCoG-Assoc, and $^\dagger$ marks ReXGradient training. Best in bold, second best underlined, per column.}
\label{tab:app_native}
\end{table*}

\paragraph{Richer inputs.}
In Table~\ref{tab:app_native}, each model receives the extra inputs supported by its release when available.
MAIRA-2 adds the lateral view, indication, technique, and comparison, CheXagent-2 adds the lateral view and indication, CheXOne and Lingshu-7B add the lateral view, UniRG-CXR adds the indication and comparison, and MedGemma 1.5 adds the indication.
MedGemma 1.5 uses the Lingshu-7B prompt here because its own prompt looped on over 5\% of validation outputs, and still produces malformed outputs on \paperValue{
}{14.1}\% of MIMIC-CXR and \paperValue{
}{9.2}\% of ReXGradient studies.
MAIRA-2's ROUGE-L on MIMIC-CXR rises from \paperValue{
}{0.170} under single-view input to \paperValue{
}{0.331} while its RadCoG-Rec moves from 0.157 to 0.105, showing that richer context improves surface phrasing without improving multi-finding recovery.
Across all six models, common--common pairs remain recovered best (\paperValue{
}{0.086} to \paperValue{
}{0.393}, above common--rare and rare--rare recovery for every model, with overall RadCoG-Rec at most \paperValue{
}{0.252}).

\paragraph{Count-matched error swaps, threshold sensitivity, and reader regressions.}
For count-matched error swaps, omission pairs match development studies sharing two findings and swap which finding is omitted by neighbor degree across 100 seeds (14,095 qualifying studies, median 5,029.5 pairs), whereas addition pairs match studies of equal finding count lacking a directed rare target and a non-target rare control that differ in companion presence (19,780 qualifying studies, median 9,183.5 pairs); paired differences reach medians of 0.270 ($[0.242, 0.306]$) on RadCoG-Rec and 0.936 ($[0.881, 0.972]$) on RadCoG-Assoc.
For threshold sensitivity, the 17-setting sweep varies $\theta_{\mathrm C}\in\{0.03,0.07\}$, $\tau_+\in\{0.03,0.07\}$, $\tau_{\to}\in\{0.08,0.12\}$, $c_{\min}\in\{10,40\}$, $\varepsilon\in\{10^{-8},10^{-4}\}$, $m_{\mathrm{pos}}\in\{1,5\}$, $m_{\to}\in\{1,10\}$, and $m_{\mathrm{add}}\in\{10,40\}$ one at a time (rebuilding the graph on training labels and text when graph parameters change), yielding maximum absolute score changes $(|\Delta \mathrm{Rec}|, |\Delta \mathrm{Assoc}|)$ of $(0.060, 0.280)$ for $\theta_{\mathrm C}$, $(0.019, 0)$ for $\tau_+$, $(0, 0.222)$ for $\tau_{\to}$, $(0.004, 0)$ for $c_{\min}$, $(0.009, 0.122)$ for $\varepsilon$, $(0.031, 0)$ for $m_{\mathrm{pos}}$, and $(0, 0)$ for $m_{\to}$ and $m_{\mathrm{add}}$.
For single-report reader controls, partial Spearman correlations correlate rank residuals of negated $M_n$ and $F_n$ with radiologist judgments on ranked $E_n$, and 5-fold ordinary least-squares regressions group folds by reference cluster across 2,000 reference-cluster bootstrap resamples with refitting.

\end{document}